\documentclass{article}
\usepackage{microtype,graphicx,booktabs,hyperref}

\usepackage[preprint]{icml2027}
\usepackage{amsmath,amssymb,multirow,colortbl,enumitem,xurl}
\definecolor{first}{HTML}{FBE0DE}
\definecolor{second}{HTML}{DDF3DF}
\definecolor{note}{HTML}{FFF9DE}
\definecolor{edge}{HTML}{E8C65A}
\newlength{\runinwidth}
\newcommand{\head}[1]{%
  \par\smallskip\noindent
  \settowidth{\runinwidth}{\textbf{#1}}%
  \textbf{#1}%
  \ifdim\runinwidth>.845\linewidth\relax\newline\else\hspace{.85em}\fi
  \ignorespaces}
\newcommand{\xt}{\kern.15pt\ensuremath{\times}}
\newcommand{\topval}[1]{{\setlength\fboxsep{1.05pt}\colorbox{first}{\textbf{#1}}}}
\newcommand{\nextval}[1]{{\setlength\fboxsep{1.05pt}\colorbox{second}{\underline{#1}}}}
\newcommand{\key}[2]{\par\smallskip\noindent\begingroup\setlength\fboxsep{0pt}\colorbox{note}{\textcolor{edge}{\vrule width2.6pt}\hspace{6pt}\begin{minipage}{\dimexpr\linewidth-15pt\relax}\vspace*{3pt}\fontsize{10}{11}\selectfont\textbf{#1}\hspace{.75em}#2\par\vspace*{3pt}\end{minipage}\hspace{6.4pt}}\endgroup\par}
\newcommand{\fullfig}[3]{\par\centering\resizebox{.995\linewidth}{!}{#1}\par\captionof{figure}{#2}\label{fig:#3}}
\icmltitlerunning{The Generalist Edge: Revisiting Speculative Decoding for Looped Transformers}
\hypersetup{pdfsubject={Preprint}}
\begin{document}
\raggedbottom\captionsetup{hypcap=false}
\setlength{\dbltextfloatsep}{12pt plus 2pt minus 2pt}
\twocolumn[{
\icmltitle{The Generalist Edge: Revisiting Speculative Decoding for Looped Transformers}
\begin{icmlauthorlist}
  \icmlauthor{Shengyin Sun}{huawei}
  \icmlauthor{Yiming Li}{huawei}
  \icmlauthor{Xianzhi Yu}{huawei}
  \icmlauthor{Ying Zhang}{huawei}
  \icmlauthor{Weihua He}{huawei}
  \icmlauthor{Yaoyuan Wang}{huawei}
  \icmlauthor{Xing Li}{huawei}
\end{icmlauthorlist}
\icmlaffiliation{huawei}{Huawei Technologies Co., Ltd}
\icmlkeywords{Looped transformers, speculative decoding, inference, benchmarking}
\vskip 0.3in
}]
\makeatletter
\ifdefined\ispreprint
  \begingroup
    \def\today{December 24, 2026}
    \let\thefootnote\relax
    \footnotetext{\hspace*{-\footnotesep}\textsuperscript{1}\csname @affilname1\endcsname.\ \\
    \Notice@String}
    \global\icml@noticeprintedtrue
  \endgroup
\else
  \printAffiliationsAndNotice{}
\fi
\makeatother
\begin{abstract}
\lefthyphenmin=3\righthyphenmin=3\relax
Looped transformers apply shared layers repeatedly, exposing tentative predictions before the final pass. Loop-aware methods can overlap early drafts or screened copies with verification. Yet predicting earlier does not guarantee decoding faster. We compare four general-purpose methods with five loop-aware baselines across model families, math and code tasks, and serving loads. In each setting we tested, the fastest method uses a trained parallel drafter originally designed for conventional transformers. This holds even on tasks rich in repeated text. In pipelines that draft one token at a time, sequential dependencies limit progress even at high accuracy. As batches grow, the cost of verifying longer drafts can outweigh the benefit of accepting more tokens per pass. These results establish well-trained general-purpose drafters as a strong baseline for speculative decoding on looped transformers. Code is available at \mbox{\href{https://github.com/sunshy-1/LoopedSpec-Bench}{https://github.com/sunshy-1/LoopedSpec-Bench}}.
\end{abstract}

\section{Introduction}
\label{sec:intro}
\begingroup\lefthyphenmin=3\righthyphenmin=3\clubpenalty=10000\widowpenalty=10000
Looped transformers increase their effective depth without adding parameters by passing each token through the same layers multiple times \citep{ouro,ink}. This weight reuse trims memory footprint while supporting strong reasoning in compact models, yet running multiple recurrent passes sequentially turns per-token decoding latency into a primary serving bottleneck. Even after a single pass, the model can make a tentative prediction for the next token. This prediction can serve as a draft for the final pass to verify, making speculative decoding a natural fit for looped transformers. Recent methods exploit the model's recurrent structure by pipelining early predictions across depths or draw on patterns of repetition in its output by using an early pass to screen copied spans \citep{wav,loops,copl,fill,lha}.

\begin{figure}[t]
  \centering
  \includegraphics[width=\columnwidth]{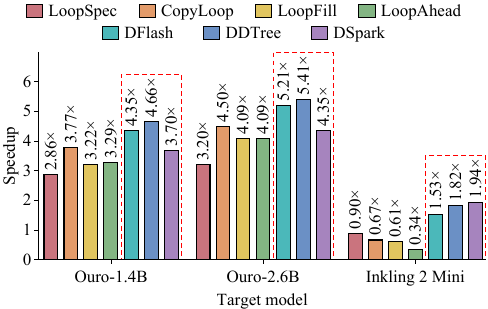}
  \caption{Speedup overview of speculative decoding \mbox{methods} on looped transformers (batch size $= 1$, greedy decoding).}
  \label{fig:overview}
\end{figure}
\begin{figure*}[t]
  \fullfig{\input{figures/evidence.tex}}{Overview of shallow drafting and repetition in looped transformers. (a)~Shallow draft acceptance rates across models. Not all models show strong agreement between shallow and final predictions. (b)~Shallow draft agreement versus decoding speedup. Even at 90\% agreement or higher, the shallow pipeline still trails DFlash when it drafts one token at a time. (c)~Match length versus match frequency. Matches of five tokens or fewer predominate on most tasks, leaving few opportunities to copy long stretches of text.}{evidence}
\end{figure*}
\begingroup\interlinepenalty=10000\relax
However, an early start alone tells us little about how these methods compare with parallel drafters developed for conventional transformers \citep{dfl,ds}. This leads naturally to the following question.\par\endgroup

\begingroup\setlength{\leftmargini}{0.6em}
\begin{quote}
\centering\itshape How well do general-purpose drafters perform on looped transformers?
\end{quote}
\endgroup

To answer this question, we compare five loop-aware baselines with generalists such as DFlash and DSpark, each trained for the model it serves. With a prediction available after a single pass, a looped transformer might seem to be its own best drafter. Surprisingly, the largest speedup on each model in Figure~\ref{fig:overview} comes from either DDTree \citep{ddt} or DSpark. A single DFlash chain also achieves a higher mean speedup than each of the five baselines on all three models.

A looped model can begin drafting earlier. How much that head start is worth depends in part on what the model can predict from a shallow pass and what the task lets it copy.
\mbox{\textbf{(i)}~High} agreement between shallow and final predictions is not universal. On every task in Figure~\ref{fig:evidence}a, Inkling accepts a smaller fraction of shallow drafts than either Ouro model, so gains from shallow drafting may not transfer across models. Nor does high agreement guarantee a speed advantage. Even in the highest-agreement GSM8K group in Figure~\ref{fig:evidence}b, DFlash remains faster than the shallow pipeline on both Ouro models. In the pipeline, the second prediction must wait for the first, and the third for the second, regardless of how often they are correct. DFlash predicts the entire block in parallel.
\mbox{\textbf{(ii)}~Copying can} also supply several tokens at once, but the repetition patterns it relies on do not generalize well across tasks. As Figure~\ref{fig:evidence}c shows, long matches are common only on HumanEval+, whereas match rates fall steeply with span length on the other datasets. In short, the gains from shallow drafting depend in part on which model we use, and those from copying depend on the kind of text we ask it to generate.

Building on the analysis above, we revisit speculative decoding for looped transformers, focusing on the potential of well-trained general-purpose drafters. Our contributions can be summarized as follows:
\begin{itemize}[label=\textcolor{black}{\textbullet},labelindent=0.8em,leftmargin=*,labelsep=0.5em,topsep=0pt,partopsep=0pt,itemsep=2pt,parsep=0pt]
  \item We build a benchmark of nine speculative decoding methods on three representative looped transformers, covering diverse tasks and inference settings.
  \item We find that the fastest method in each setting uses a trained general-purpose drafter. Even as the leading loop-aware method changes, these drafters remain a surprisingly strong baseline.
  \item We show how sequential dependencies in drafting and the cost per pass under load can limit the gains from early predictions in looped transformers.
\end{itemize}
\par\endgroup

\begingroup\lefthyphenmin=3\righthyphenmin=3\clubpenalty=10000\widowpenalty=10000
\section{Related Work}
\label{sec:related}
\begin{figure*}[t]
\centering
\input{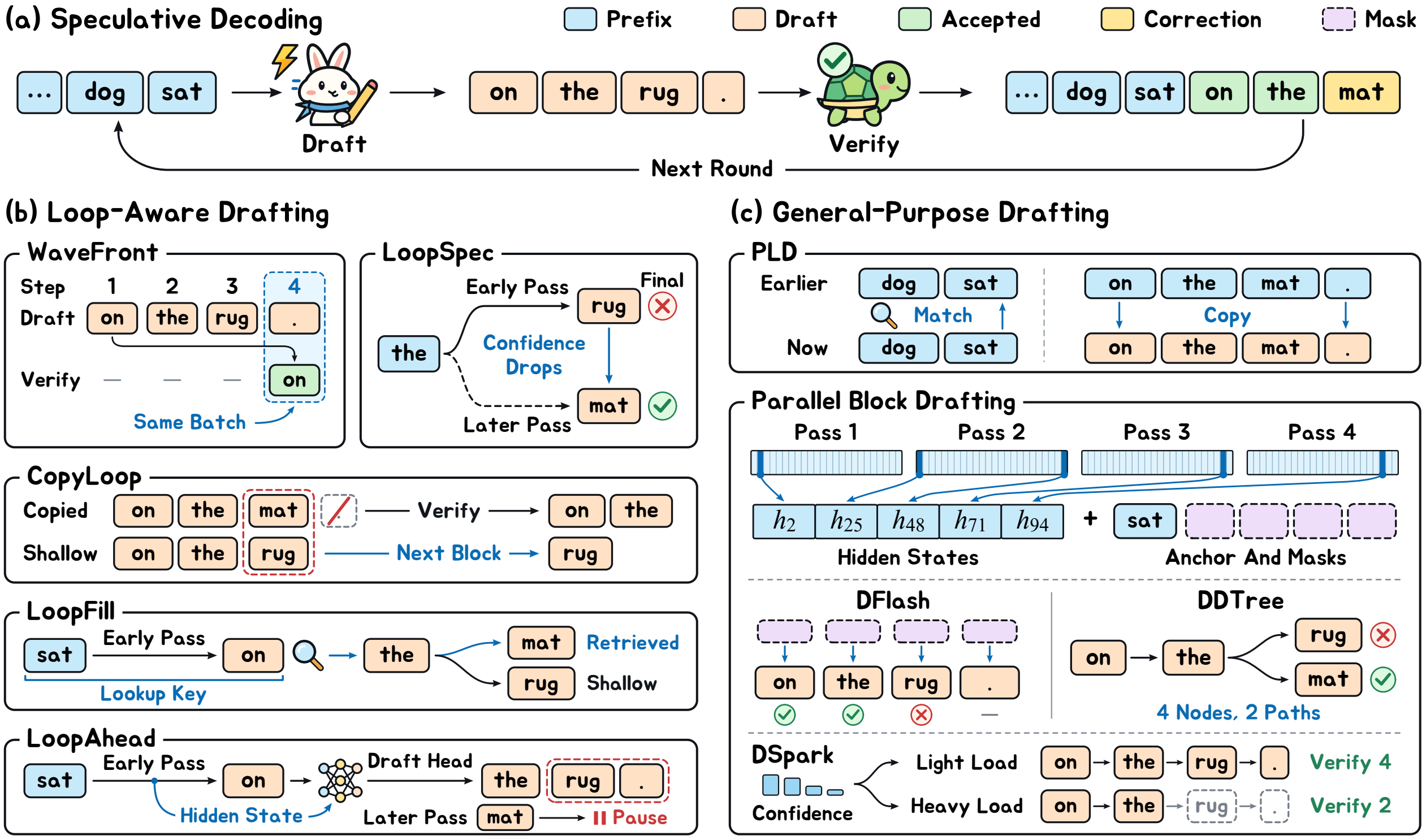}
\caption{Overview of speculative decoding methods in our benchmark. (a)~A fast drafter proposes several tokens for parallel verification. (b)~Loop-aware methods use early passes to predict tokens, guide retrieval or screen continuations copied after an $n$-gram match. (c)~General-purpose methods adapted from conventional transformers retrieve text or predict several tokens in parallel.}
\label{fig:framework}
\end{figure*}
In this section, we first review general-purpose speculative decoding \citep{specsv,scale} and then turn to loop-aware methods. The latter use early passes of a looped transformer to propose or screen tokens.

\begingroup\clubpenalties 4 10000 10000 10000 0\relax
\head{General-Purpose Speculative Decoding}
Early work paired a small language model with a larger target that verifies a proposed continuation in parallel \citep{lev,chen}. Prompt Lookup Decoding~(PLD) exploits repetition directly. It finds an earlier occurrence of the current suffix and copies the text that followed it \citep{pld}. Learned drafters can also draw on the target's hidden states. EAGLE-3 combines features from several layers to predict one token at a time \citep{e3}, while DFlash uses block diffusion to predict several positions at once \citep{dfl}. This leaves a choice of which continuations to verify. DDTree uses the predictions at each position to build a tree of alternatives \citep{ddt}. DSpark models dependencies within a block and adjusts the verification length to the drafter's confidence and the serving load \citep{ds}.\par\endgroup

\head{Loop-Aware Speculative Decoding}
In models such as Ouro and Inkling~2~Mini, each token passes through a shared stack of layers several times \citep{ouro,ink}. WaveFront and LoopSpec batch tokens at different depths to overlap shallow drafting with verification \citep{wav,loops}. CopyLoop screens retrieved spans with a shallow pass \citep{copl}, whereas LoopFill extends shallow predictions with retrieved continuations in a single draft tree \citep{fill}. LoopAhead trains a lightweight head to predict several tokens from early states and uses deeper passes to select branches \citep{lha}. Table~\ref{tab:b1} shows how the gains of these five methods vary across models and tasks. This sensitivity makes it worth revisiting general-purpose drafters even as recent work brings parallel drafting to shallow passes \citep{loopd,lma,loopflash}.\par\endgroup

\section{Benchmark Construction}
\label{sec:design}
\begin{table*}[t]
\caption{Overview of the speculative decoding methods in our benchmark and their key characteristics.}
\label{tab:methods}
\centering
\fontsize{8.5}{10.0}\selectfont
\setlength{\tabcolsep}{2.25pt}
\renewcommand{\arraystretch}{1.19}
\newcommand{\yes}{\textcolor{green!47!black}{\(\checkmark\)}}
\scalebox{0.97}{%
\begin{tabular*}{\linewidth}{@{\extracolsep{\fill}}llcccc@{}}
\toprule
\multirow{2}{*}{\textbf{Method}} & \multirow{2}{*}{\textbf{Key Idea}} &
\multicolumn{3}{c}{\textbf{Drafting And Verification}} & \multirow{2}{*}{\textbf{Category}}\\
\cmidrule(lr){3-5}
& & Proposal & Greedy & Sampling & \\
\midrule
WaveFront~\citep{wav} & Pipelined Drafting across Recurrent Passes & Token & \yes & \yes & Loop-Aware\\
LoopSpec~\citep{loops} & Branching on Low-Confidence Predictions & Token & \yes & \yes & Loop-Aware\\
CopyLoop~\citep{copl} & Shallow Screening of Copied Spans & Chain & \yes & \yes & Loop-Aware\\
LoopFill~\citep{fill} & Retrieval Guided by Shallow Predictions & Tree & \yes & \yes & Loop-Aware\\
LoopAhead~\citep{lha} & Multi-Token Drafting from Early Hidden States & Chain & \yes & \yes & Loop-Aware\\
\midrule
PLD~\citep{pld} & Suffix-Based Continuation Lookup & Chain & \yes & \yes & General-Purpose\\
DFlash~\citep{dfl} & Parallel Prediction of Masked Tokens & Chain & \yes & \yes & General-Purpose\\
DDTree~\citep{ddt} & Tree Construction from DFlash Predictions & Tree & \yes & \yes & General-Purpose\\
DSpark~\citep{ds} & Verification Length by Confidence And Load & Chain & \yes & \yes & General-Purpose\\
\bottomrule
\end{tabular*}%
}
\end{table*}
\begingroup\lefthyphenmin=3\righthyphenmin=3\relax
In this section, we introduce the target models and tasks in our benchmark. We then describe the nine speculative decoding methods in Table~\ref{tab:methods} and illustrate their drafting strategies in Figure~\ref{fig:framework}.

\subsection{Target Models}
\label{sec:targets}
We study three models from two families that differ in the number of passes per token and in how reliably a shallow prediction anticipates the final output.
\begin{itemize}[leftmargin=1.25em,labelsep=.55em,topsep=3pt,itemsep=4pt,parsep=0pt,partopsep=0pt]
\item \textbf{Ouro} \citep{ouro}. Ouro-1.4B and Ouro-2.6B apply a shared stack four times. The two sizes let us compare methods at the same recurrent depth. A first-pass proposal can overlap with the three remaining passes over the current token.
\item \textbf{Inkling 2 Mini} \citep{ink}. The production model runs its middle stack three times. Compared with Ouro, Inkling leaves fewer passes to overlap with drafting and accepts a smaller fraction of shallow proposals on every task in Figure~\ref{fig:evidence}a.
\end{itemize}

\subsection{Evaluation Tasks}
\label{sec:tasks}
We pair tasks within each domain to test whether speedups transfer across the repetition patterns seen in Figure~\ref{fig:evidence}c. Following prior work on speculative decoding \citep{loops,copl}, we study mathematical reasoning and Python code generation. The mathematics tasks range from grade-school word problems in GSM8K \citep{gsm} to competition problems in \mbox{MATH-500} \citep{math,m500}. For code generation, HumanEval+ asks the model to complete a function given its signature and docstring \citep{human,eval}, while MBPP+ asks it to implement a program from a short description \citep{mbpp,eval}.

\subsection{Speculative Decoding Methods}
\label{sec:methods}
The five \emph{loop-aware} baselines in Table~\ref{tab:methods} use early predictions or a lightweight head attached to an intermediate state. The four \emph{general-purpose} methods adapt drafting strategies from conventional transformers.
\begin{table*}[t]
\definecolor{lenink}{HTML}{355B72}
\caption{Summary of experimental results with batch size $B=1$. $S$ and \textcolor{lenink}{$g$} denote speedup over AR and mean acceptance length, respectively. The \topval{best} and \nextval{second-best} speedups are highlighted for each target model.}\label{tab:b1}
\centering
\fontsize{8.2}{9.7}\selectfont
\setlength{\tabcolsep}{1.6pt}\renewcommand{\arraystretch}{1.075}
\newcommand{\paired}[2]{\makebox[16.7pt][c]{#1}\hspace{3pt}\makebox[14.4pt][r]{\textcolor{lenink}{#2}}}
\newcommand{\hepair}[2]{\makebox[16.7pt][c]{#1}\hspace{3pt}\makebox[18.5pt][r]{\textcolor{lenink}{#2}}}
\newcommand{\sgpair}{\paired{$S$}{\makebox[14.4pt]{$g$}}}
\begin{tabular*}{\linewidth}{@{\extracolsep{\fill}}cl@{\hspace{5pt}}ccccc@{\hspace{8.5pt}}ccccc@{}}
\toprule
\multirow{3}{*}{Target}&\multirow{3}{*}{Method}&\multicolumn{5}{c}{Greedy Decoding ($T=0$, $p=\mathrm{N/A}$)}&\multicolumn{5}{c}{Sampling-Based Decoding ($T=1$, $p=0.7$)}\\
\cmidrule(lr){3-7}\cmidrule(lr){8-12}
&&GSM8K & MATH-500 & HumanEval+ & MBPP+ & Mean &GSM8K & MATH-500 & HumanEval+ & MBPP+ & Mean\\
\cmidrule(lr{2pt}){3-3}\cmidrule(l{2pt}r{2pt}){4-4}\cmidrule(l{2pt}r{2pt}){5-5}\cmidrule(l{2pt}r{2pt}){6-6}\cmidrule(l{2pt}r{4pt}){7-7}\cmidrule(l{4pt}r{2pt}){8-8}\cmidrule(l{2pt}r{2pt}){9-9}\cmidrule(l{2pt}r{2pt}){10-10}\cmidrule(l{2pt}r{2pt}){11-11}\cmidrule(l{2pt}){12-12}
&&\sgpair&\sgpair&\hepair{$S$}{\makebox[14.4pt]{$g$}}&\sgpair&\sgpair&\sgpair&\sgpair&\hepair{$S$}{\makebox[14.4pt]{$g$}}&\sgpair&\sgpair\\
\midrule
\multirow{10}{*}{\shortstack[c]{Ouro\\1.4B}} & AR & \paired{1.00}{1.00} & \paired{1.00}{1.00} & \hepair{1.00}{1.00} & \paired{1.00}{1.00} & \paired{1.00}{1.00} & \paired{1.00}{1.00} & \paired{1.00}{1.00} & \hepair{1.00}{1.00} & \paired{1.00}{1.00} & \paired{1.00}{1.00} \\
 & WaveFront & \paired{2.53}{3.07} & \paired{2.63}{3.21} & \hepair{2.98}{3.66} & \paired{2.62}{3.23} & \paired{2.68}{3.29} & \paired{2.04}{2.79} & \paired{2.22}{3.00} & \hepair{2.55}{3.45} & \paired{2.12}{2.92} & \paired{2.22}{3.04} \\
 & LoopSpec & \paired{2.76}{3.51} & \paired{2.85}{3.51} & \hepair{3.07}{3.85} & \paired{2.78}{3.59} & \paired{2.86}{3.62} & \paired{2.39}{3.37} & \paired{2.51}{3.43} & \hepair{2.72}{3.73} & \paired{2.41}{3.39} & \paired{2.50}{3.48} \\
 & CopyLoop & \paired{3.35}{4.93} & \paired{\nextval{3.38}}{5.10} & \hepair{5.95}{8.91} & \paired{3.00}{4.07} & \paired{3.77}{5.75} & \paired{2.59}{4.03} & \paired{2.72}{4.50} & \hepair{4.63}{7.52} & \paired{2.35}{3.51} & \paired{2.96}{4.89} \\
 & LoopFill & \paired{2.89}{5.84} & \paired{3.05}{6.37} & \hepair{4.53}{9.30} & \paired{2.70}{5.37} & \paired{3.22}{6.72} & \paired{2.38}{5.14} & \paired{2.66}{5.97} & \hepair{3.78}{8.21} & \paired{2.34}{5.01} & \paired{2.74}{6.08} \\
 & LoopAhead & \paired{3.60}{6.04} & \paired{3.26}{5.74} & \hepair{3.48}{5.93} & \paired{2.86}{4.73} & \paired{3.29}{5.61} & \paired{1.87}{3.28} & \paired{1.86}{3.40} & \hepair{2.13}{3.71} & \paired{1.85}{3.27} & \paired{1.92}{3.42} \\
\cmidrule(l){2-12}
 & PLD & \paired{1.60}{1.88} & \paired{1.48}{1.83} & \hepair{2.61}{3.08} & \paired{1.19}{1.30} & \paired{1.65}{2.02} & \paired{1.43}{1.76} & \paired{1.44}{1.82} & \hepair{2.34}{2.78} & \paired{1.11}{1.26} & \paired{1.52}{1.91} \\
 & DFlash & \paired{\nextval{4.90}}{7.38} & \paired{\nextval{3.38}}{5.51} & \hepair{\topval{7.06}}{10.54} & \paired{3.05}{4.29} & \paired{\nextval{4.35}}{6.93} & \paired{\nextval{4.13}}{6.29} & \paired{3.18}{5.29} & \hepair{\topval{6.26}}{9.41} & \paired{\nextval{2.81}}{4.00} & \paired{\nextval{3.90}}{6.25} \\
 & DDTree & \paired{\topval{5.03}}{7.96} & \paired{\topval{3.86}}{6.52} & \hepair{\nextval{7.04}}{11.03} & \paired{\topval{3.45}}{5.14} & \paired{\topval{4.66}}{7.66} & \paired{\topval{4.36}}{7.04} & \paired{\topval{3.52}}{6.19} & \hepair{\nextval{6.18}}{9.88} & \paired{\topval{3.20}}{4.85} & \paired{\topval{4.17}}{6.99} \\
 & DSpark & \paired{3.96}{5.73} & \paired{3.35}{4.89} & \hepair{4.52}{6.84} & \paired{\nextval{3.11}}{4.67} & \paired{3.70}{5.53} & \paired{3.56}{5.13} & \paired{\nextval{3.30}}{4.67} & \hepair{4.33}{6.35} & \paired{2.76}{4.20} & \paired{3.44}{5.09} \\
\midrule
\multirow{10}{*}{\shortstack[c]{Ouro\\2.6B}} & AR & \paired{1.00}{1.00} & \paired{1.00}{1.00} & \hepair{1.00}{1.00} & \paired{1.00}{1.00} & \paired{1.00}{1.00} & \paired{1.00}{1.00} & \paired{1.00}{1.00} & \hepair{1.00}{1.00} & \paired{1.00}{1.00} & \paired{1.00}{1.00} \\
 & WaveFront & \paired{2.94}{3.35} & \paired{3.10}{3.47} & \hepair{3.31}{3.75} & \paired{2.88}{3.26} & \paired{3.05}{3.46} & \paired{2.60}{3.16} & \paired{2.76}{3.30} & \hepair{2.99}{3.60} & \paired{2.50}{3.02} & \paired{2.71}{3.27} \\
 & LoopSpec & \paired{3.14}{3.68} & \paired{3.19}{3.70} & \hepair{3.38}{3.89} & \paired{3.09}{3.67} & \paired{3.20}{3.74} & \paired{2.99}{3.62} & \paired{3.08}{3.66} & \hepair{3.19}{3.83} & \paired{2.88}{3.61} & \paired{3.03}{3.68} \\
 & CopyLoop & \paired{4.20}{5.61} & \paired{4.18}{5.91} & \hepair{6.71}{9.09} & \paired{3.48}{4.36} & \paired{4.50}{6.24} & \paired{3.70}{5.01} & \paired{3.63}{5.36} & \hepair{5.36}{7.27} & \paired{3.11}{4.04} & \paired{3.87}{5.42} \\
 & LoopFill & \paired{3.76}{6.18} & \paired{4.12}{7.35} & \hepair{5.47}{9.12} & \paired{3.31}{5.35} & \paired{4.09}{7.00} & \paired{3.21}{5.45} & \paired{3.46}{6.40} & \hepair{4.48}{7.77} & \paired{2.97}{5.03} & \paired{3.49}{6.16} \\
 & LoopAhead & \paired{4.89}{6.81} & \paired{3.75}{5.99} & \hepair{4.20}{6.33} & \paired{3.64}{5.27} & \paired{4.09}{6.10} & \paired{2.45}{3.53} & \paired{2.58}{3.63} & \hepair{2.60}{3.77} & \paired{2.39}{3.44} & \paired{2.50}{3.59} \\
\cmidrule(l){2-12}
 & PLD & \paired{1.57}{1.84} & \paired{1.56}{1.86} & \hepair{2.57}{2.92} & \paired{1.25}{1.36} & \paired{1.67}{2.00} & \paired{1.43}{1.72} & \paired{1.50}{1.82} & \hepair{2.13}{2.50} & \paired{1.18}{1.29} & \paired{1.52}{1.83} \\
 & DFlash & \paired{\nextval{5.38}}{7.52} & \paired{4.57}{7.22} & \hepair{\nextval{7.32}}{10.09} & \paired{\nextval{4.09}}{5.34} & \paired{\nextval{5.21}}{7.54} & \paired{\nextval{4.51}}{6.36} & \paired{3.91}{6.32} & \hepair{\nextval{6.14}}{8.46} & \paired{\nextval{3.71}}{4.90} & \paired{\nextval{4.48}}{6.51} \\
 & DDTree & \paired{\topval{5.57}}{8.17} & \paired{\topval{4.91}}{8.07} & \hepair{\topval{7.41}}{10.74} & \paired{\topval{4.24}}{5.89} & \paired{\topval{5.41}}{8.22} & \paired{\topval{4.83}}{7.15} & \paired{\topval{4.30}}{7.20} & \hepair{\topval{6.25}}{9.05} & \paired{\topval{4.05}}{5.63} & \paired{\topval{4.79}}{7.26} \\
 & DSpark & \paired{4.43}{5.89} & \paired{\nextval{4.58}}{5.87} & \hepair{4.81}{6.65} & \paired{3.67}{5.03} & \paired{4.35}{5.86} & \paired{3.74}{5.21} & \paired{\nextval{4.15}}{5.29} & \hepair{4.29}{6.00} & \paired{3.43}{4.58} & \paired{3.89}{5.27} \\
\midrule
\multirow{10}{*}{\shortstack[c]{Inkling\\2 Mini}} & AR & \paired{1.00}{1.00} & \paired{1.00}{1.00} & \hepair{1.00}{1.00} & \paired{1.00}{1.00} & \paired{1.00}{1.00} & \paired{1.00}{1.00} & \paired{1.00}{1.00} & \hepair{1.00}{1.00} & \paired{1.00}{1.00} & \paired{1.00}{1.00} \\
 & WaveFront & \paired{0.94}{1.88} & \paired{0.95}{1.91} & \hepair{0.94}{1.88} & \paired{0.90}{1.82} & \paired{0.93}{1.87} & \paired{0.83}{1.80} & \paired{0.84}{1.81} & \hepair{0.80}{1.75} & \paired{0.80}{1.73} & \paired{0.82}{1.77} \\
 & LoopSpec & \paired{0.90}{2.02} & \paired{0.92}{2.06} & \hepair{0.90}{2.03} & \paired{0.88}{1.97} & \paired{0.90}{2.02} & \paired{0.83}{2.02} & \paired{0.84}{2.04} & \hepair{0.81}{1.97} & \paired{0.79}{1.94} & \paired{0.82}{1.99} \\
 & CopyLoop & \paired{0.68}{2.43} & \paired{0.67}{2.41} & \hepair{0.68}{2.65} & \paired{0.65}{2.22} & \paired{0.67}{2.43} & \paired{0.61}{2.29} & \paired{0.59}{2.22} & \hepair{0.54}{2.17} & \paired{0.57}{2.07} & \paired{0.58}{2.19} \\
 & LoopFill & \paired{0.63}{3.51} & \paired{0.59}{3.18} & \hepair{0.65}{3.55} & \paired{0.56}{3.04} & \paired{0.61}{3.32} & \paired{0.58}{3.36} & \paired{0.54}{3.07} & \hepair{0.53}{3.02} & \paired{0.51}{2.91} & \paired{0.54}{3.09} \\
 & LoopAhead & \paired{0.36}{2.61} & \paired{0.35}{2.56} & \hepair{0.33}{2.40} & \paired{0.33}{2.36} & \paired{0.34}{2.48} & \paired{0.47}{2.02} & \paired{0.48}{2.03} & \hepair{0.46}{1.95} & \paired{0.45}{1.94} & \paired{0.46}{1.99} \\
\cmidrule(l){2-12}
 & PLD & \paired{0.69}{1.69} & \paired{0.59}{1.49} & \hepair{0.69}{1.83} & \paired{0.61}{1.47} & \paired{0.64}{1.62} & \paired{0.66}{1.68} & \paired{0.56}{1.47} & \hepair{0.66}{1.76} & \paired{0.58}{1.45} & \paired{0.61}{1.59} \\
 & DFlash & \paired{1.77}{4.80} & \paired{1.49}{3.93} & \hepair{1.54}{4.10} & \paired{1.36}{3.64} & \paired{1.53}{4.12} & \paired{1.66}{4.51} & \paired{1.41}{3.73} & \hepair{1.31}{3.51} & \paired{1.28}{3.45} & \paired{1.41}{3.80} \\
 & DDTree & \paired{\topval{2.07}}{5.73} & \paired{\nextval{1.79}}{4.84} & \hepair{\nextval{1.77}}{5.02} & \paired{\nextval{1.67}}{4.54} & \paired{\nextval{1.82}}{5.03} & \paired{\topval{1.91}}{5.45} & \paired{\nextval{1.64}}{4.61} & \hepair{\nextval{1.54}}{4.50} & \paired{\nextval{1.55}}{4.36} & \paired{\nextval{1.65}}{4.73} \\
 & DSpark & \paired{\nextval{1.92}}{3.69} & \paired{\topval{1.95}}{3.61} & \hepair{\topval{2.07}}{3.95} & \paired{\topval{1.81}}{3.54} & \paired{\topval{1.94}}{3.70} & \paired{\nextval{1.84}}{3.62} & \paired{\topval{1.79}}{3.44} & \hepair{\topval{1.75}}{3.51} & \paired{\topval{1.72}}{3.40} & \paired{\topval{1.77}}{3.49}
\\
\bottomrule
\end{tabular*}
\end{table*}
\head{Loop-Aware Drafters}
An early pass can predict the next token or feed a learned head that proposes several at once. It can also guide retrieval or screen copied text. The five methods below differ in how they use these signals.
\begin{itemize}[leftmargin=1.25em,labelsep=.55em,topsep=3pt,itemsep=4pt,parsep=0pt,partopsep=0pt]
\item \emph{WaveFront} uses the first pass to propose the next token. By batching token positions at different recurrent depths, it can extend the draft and verify an earlier proposal in a single call to the shared transformer layers.
\item \clubpenalty=10000\relax\emph{LoopSpec} starts a branch with a shallow prediction. If a deeper pass assigns low confidence to that prediction, it can start a second branch for the same position. The alternative gives the verifier a path to follow if it rejects the first proposal.
\item \emph{CopyLoop} finds the most recent match for the current suffix in the prompt or the text generated so far. It copies up to six tokens following that match. A shallow pass screens the copied span so that only the surviving prefix proceeds to deeper verification.
\item \emph{LoopFill} uses shallow predictions as starting points for retrieval. It extends them with matching continuations from the current context or earlier responses, then merges shared prefixes into a tree for verification.
\item \emph{LoopAhead} trains a lightweight head to predict several tokens from an early hidden state. When a proposed token reaches the same recurrent depth, the head can extend the draft from that token. A scheduler then selects which branches of the draft tree to explore next.
\end{itemize}

\begingroup\clubpenalty=10000\widowpenalty=10000\relax
\head{General-Purpose Drafters}
Of the four methods below, PLD retrieves text directly from the prefix. The other three use one of two trained parallel drafters, DFlash or DSpark, and differ in how they select and verify candidates.\par\endgroup
\begin{itemize}[leftmargin=1.25em,labelsep=.55em,topsep=3pt,itemsep=4pt,parsep=0pt,partopsep=0pt]
\item \emph{PLD} searches the prompt and the generated text for an earlier occurrence of the current suffix and proposes the tokens that followed it.
\item \emph{DFlash} predicts a masked block in parallel from the target's hidden states. The target verifies the resulting token sequence as a single chain in one forward pass.
\item \emph{DDTree} turns DFlash's block predictions into a tree, trading some depth for alternative continuations where the drafter assigns similar scores to several tokens.
\item \emph{DSpark} models dependencies within a block and uses the drafter's confidence and the current serving load to decide how many draft positions the target should verify.
\end{itemize}

\par\endgroup

\setcounter{dbltopnumber}{1}
\section{Experiments}
\subsection{Experimental Setup}
\label{sec:protocol}
\begingroup\lefthyphenmin=3\righthyphenmin=3\relax
We use \mbox{autoregressive decoding (AR)} as the baseline for all nine methods in SGLang \citep{sg}. We evaluate Ouro-1.4B, Ouro-2.6B, and Inkling~2~Mini on GSM8K, MATH-500, HumanEval+, and MBPP+. We train DFlash on each target's responses to Open-PerfectBlend prompts \citep{opb}. For DSpark, we train a drafter on the same responses for each Ouro model and use the weights released with Inkling~2~Mini. We evaluate both greedy decoding and \mbox{sampling-based} decoding, using continuous batching for concurrent requests. For sampling, we set the temperature to $T=1$ and the cumulative probability threshold to $p=0.7$. Generation stops at the end-of-sequence (EOS) token or the output limit. The limit is 1,024 tokens on GSM8K and MBPP+, compared with 2,048 on MATH-500. On HumanEval+, we allow up to 1,024 tokens for Ouro and 8,192 for Inkling~2~Mini. We report \emph{speedup} ($S$), the ratio of a method's decoding throughput to that of AR, and \emph{mean acceptance length} ($g$), the average number of tokens committed per request per equivalent full pass through the target model. More details can be seen in Appendix~\ref{app:impl}.
\par\endgroup
\subsection{Single-Request Decoding}
\label{sec:results}
\begin{table*}[t]
\caption{Summary of experimental results with continuous batching. Entries show speedup over AR under greedy decoding at batch sizes $B=4$ and $B=16$. The \topval{best} and \nextval{second-best} speedups are highlighted for each target model.}\label{tab:four}
\centering
\fontsize{8.5}{10.0}\selectfont
\setlength{\tabcolsep}{2.25pt}\renewcommand{\arraystretch}{1.075}
\newcommand{\loads}{$B=4$ & $B=16$}
\begin{tabular*}{\linewidth}{@{\extracolsep{\fill}}cl@{\hspace{8pt}}cc@{\hspace{9pt}}cc@{\hspace{9pt}}cc@{\hspace{9pt}}cc@{\hspace{9pt}}cc@{}}
\toprule
\multirow{2}{*}{\textbf{Target}}&\multirow{2}{*}{\textbf{Method}}&
\multicolumn{2}{@{}c@{\hspace{9pt}}}{\textbf{GSM8K}}&\multicolumn{2}{@{}c@{\hspace{9pt}}}{\textbf{MATH-500}}&
\multicolumn{2}{@{}c@{\hspace{9pt}}}{\textbf{HumanEval+}}&\multicolumn{2}{@{}c@{\hspace{9pt}}}{\textbf{MBPP+}}&\multicolumn{2}{c}{\textbf{Mean}}\\
\cmidrule(l{0pt}r{9pt}){3-4}\cmidrule(l{0pt}r{9pt}){5-6}\cmidrule(l{0pt}r{9pt}){7-8}\cmidrule(l{0pt}r{9pt}){9-10}\cmidrule{11-12}
&&\loads&\loads&\loads&\loads&\loads\\
\midrule
\multirow{10}{*}{\shortstack[c]{Ouro\\1.4B}} & AR & 1.00\xt & 1.00\xt & 1.00\xt & 1.00\xt & 1.00\xt & 1.00\xt & 1.00\xt & 1.00\xt & 1.00\xt & 1.00\xt \\
 & WaveFront & 2.18\xt & 1.58\xt & 2.06\xt & 1.55\xt & 2.48\xt & 1.93\xt & 2.22\xt & 1.78\xt & 2.23\xt & 1.70\xt \\
 & LoopSpec & 2.45\xt & 1.65\xt & 2.23\xt & 1.63\xt & 2.62\xt & 1.98\xt & 2.43\xt & 1.85\xt & 2.43\xt & 1.77\xt \\
 & CopyLoop & 2.31\xt & 0.86\xt & 2.12\xt & 0.93\xt & 3.67\xt & 1.41\xt & 2.29\xt & 1.00\xt & 2.53\xt & 1.03\xt \\
 & LoopFill & 1.43\xt & 0.43\xt & 1.49\xt & 0.52\xt & 2.25\xt & 0.71\xt & 1.29\xt & 0.37\xt & 1.58\xt & 0.49\xt \\
 & LoopAhead & 2.37\xt & 0.90\xt & 1.96\xt & 0.84\xt & 2.16\xt & 0.80\xt & 1.78\xt & 0.69\xt & 2.06\xt & 0.80\xt \\
\cmidrule(l){2-12}
 & PLD & 1.18\xt & 0.48\xt & 1.10\xt & 0.55\xt & 1.99\xt & 0.98\xt & 0.98\xt & 0.52\xt & 1.26\xt & 0.61\xt \\
 & DFlash & \nextval{5.11\xt} & \topval{4.16\xt} & 3.16\xt & 2.97\xt & \topval{6.83\xt} & \topval{6.08\xt} & 2.88\xt & 2.53\xt & \nextval{4.22\xt} & 3.71\xt \\
 & DDTree & \topval{5.16\xt} & \nextval{4.05\xt} & \nextval{3.38\xt} & \nextval{3.10\xt} & \nextval{6.71\xt} & \nextval{5.81\xt} & \topval{3.26\xt} & \nextval{2.78\xt} & \topval{4.42\xt} & \nextval{3.77\xt} \\
 & DSpark & 3.99\xt & 3.82\xt & \topval{3.54\xt} & \topval{3.65\xt} & 4.65\xt & 4.85\xt & \nextval{3.12\xt} & \topval{3.32\xt} & 3.78\xt & \topval{3.87\xt} \\
\midrule
\multirow{10}{*}{\shortstack[c]{Ouro\\2.6B}} & AR & 1.00\xt & 1.00\xt & 1.00\xt & 1.00\xt & 1.00\xt & 1.00\xt & 1.00\xt & 1.00\xt & 1.00\xt & 1.00\xt \\
 & WaveFront & 2.44\xt & 1.84\xt & 2.26\xt & 1.68\xt & 2.75\xt & 2.16\xt & 2.49\xt & 2.06\xt & 2.48\xt & 1.93\xt \\
 & LoopSpec & 2.65\xt & 1.95\xt & 2.32\xt & 1.65\xt & 2.76\xt & 2.17\xt & 2.72\xt & 2.09\xt & 2.61\xt & 1.95\xt \\
 & CopyLoop & 2.94\xt & 1.16\xt & 2.69\xt & 1.17\xt & 4.49\xt & 1.73\xt & 2.78\xt & 1.27\xt & 3.15\xt & 1.31\xt \\
 & LoopFill & 1.94\xt & 0.62\xt & 2.06\xt & 0.74\xt & 2.85\xt & 0.93\xt & 1.91\xt & 0.52\xt & 2.16\xt & 0.69\xt \\
 & LoopAhead & 3.04\xt & 1.18\xt & 2.04\xt & 0.92\xt & 2.75\xt & 1.05\xt & 2.48\xt & 0.93\xt & 2.55\xt & 1.01\xt \\
\cmidrule(l){2-12}
 & PLD & 1.12\xt & 0.48\xt & 1.05\xt & 0.52\xt & 1.93\xt & 0.94\xt & 1.10\xt & 0.54\xt & 1.26\xt & 0.60\xt \\
 & DFlash & \nextval{5.39\xt} & \nextval{4.52\xt} & 4.12\xt & 3.80\xt & \topval{7.01\xt} & \topval{6.24\xt} & \nextval{3.84\xt} & 3.25\xt & \nextval{4.94\xt} & 4.32\xt \\
 & DDTree & \topval{5.50\xt} & \topval{4.57\xt} & \nextval{4.38\xt} & \nextval{4.02\xt} & \nextval{7.00\xt} & \nextval{6.00\xt} & \topval{4.26\xt} & \nextval{3.38\xt} & \topval{5.18\xt} & \nextval{4.39\xt} \\
 & DSpark & 4.20\xt & 4.45\xt & \topval{4.70\xt} & \topval{4.70\xt} & 4.83\xt & 4.94\xt & 3.69\xt & \topval{3.67\xt} & 4.33\xt & \topval{4.41\xt} \\
\midrule
\multirow{10}{*}{\shortstack[c]{Inkling\\2 Mini}} & AR & 1.00\xt & 1.00\xt & 1.00\xt & 1.00\xt & 1.00\xt & 1.00\xt & 1.00\xt & 1.00\xt & 1.00\xt & 1.00\xt \\
 & WaveFront & 0.73\xt & 0.86\xt & 0.77\xt & 0.82\xt & 0.76\xt & 0.90\xt & 0.73\xt & 0.82\xt & 0.75\xt & 0.85\xt \\
 & LoopSpec & 0.74\xt & 0.81\xt & 0.75\xt & 0.82\xt & 0.75\xt & 0.86\xt & 0.71\xt & 0.80\xt & 0.74\xt & 0.82\xt \\
 & CopyLoop & 0.52\xt & 0.38\xt & 0.51\xt & 0.33\xt & 0.51\xt & 0.34\xt & 0.49\xt & 0.36\xt & 0.51\xt & 0.35\xt \\
 & LoopFill & 0.46\xt & 0.24\xt & 0.43\xt & 0.21\xt & 0.51\xt & 0.25\xt & 0.41\xt & 0.21\xt & 0.45\xt & 0.23\xt \\
 & LoopAhead & 0.27\xt & 0.30\xt & 0.27\xt & 0.27\xt & 0.26\xt & 0.26\xt & 0.26\xt & 0.26\xt & 0.26\xt & 0.27\xt \\
\cmidrule(l){2-12}
 & PLD & 0.60\xt & 0.46\xt & 0.51\xt & 0.37\xt & 0.63\xt & 0.49\xt & 0.53\xt & 0.41\xt & 0.57\xt & 0.43\xt \\
 & DFlash & \nextval{1.72\xt} & 1.55\xt & 1.43\xt & 1.28\xt & 1.41\xt & \nextval{1.49\xt} & 1.32\xt & 1.25\xt & 1.46\xt & 1.39\xt \\
 & DDTree & \topval{1.88\xt} & \nextval{1.77\xt} & \topval{1.65\xt} & \nextval{1.34\xt} & \nextval{1.63\xt} & 1.43\xt & \topval{1.53\xt} & \nextval{1.37\xt} & \topval{1.67\xt} & \nextval{1.47\xt} \\
 & DSpark & 1.52\xt & \topval{1.93\xt} & \nextval{1.58\xt} & \topval{1.61\xt} & \topval{1.74\xt} & \topval{1.92\xt} & \nextval{1.45\xt} & \topval{1.72\xt} & \nextval{1.57\xt} & \topval{1.79\xt}
\\
\bottomrule
\end{tabular*}
\end{table*}
\begingroup\lefthyphenmin=3\righthyphenmin=3\relax
For every model and task in Table~\ref{tab:b1}, the fastest method under each decoding policy uses a trained general-purpose drafter. On Inkling~2~Mini, mean speedups under greedy decoding range from $1.53\times$ to $1.94\times$ for DFlash, DDTree, and DSpark. On this model, the five loop-aware baselines fall short of AR throughput. On both Ouro models, a single DFlash chain matches or exceeds the best loop-aware speedup on each task. HumanEval+ stands out in Figure~\ref{fig:evidence}c for its frequent long matches. Even here, DFlash achieves $7.32\times$ on Ouro-2.6B, compared with $6.71\times$ for CopyLoop. Under sampling, peak speedups are lower, but the fastest method for each model and task stays the same.\par\endgroup
\begin{figure*}[t]
\centering
\includegraphics[width=\linewidth]{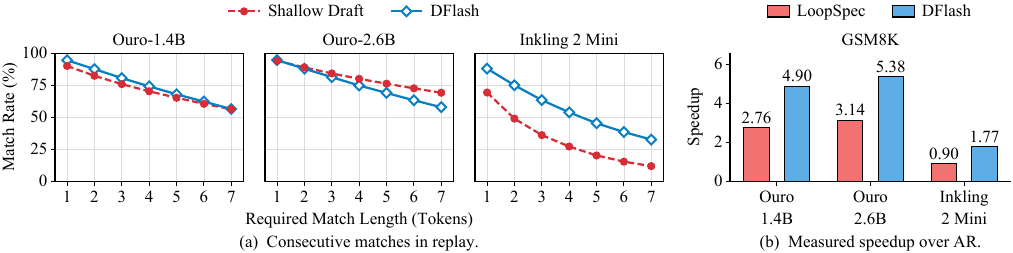}
\caption{Prediction accuracy and decoding speed on GSM8K. (a)~The curves show how often each draft matches the next one to seven tokens in sequence. At seven tokens, the two methods are nearly tied on Ouro-1.4B. Shallow drafting leads on Ouro-2.6B, while DFlash leads on Inkling~2~Mini. (b)~Despite these differences, DFlash decodes faster than LoopSpec on all three models at $B=1$.}
\label{fig:prefix}
\end{figure*}

\begingroup\lefthyphenmin=3\righthyphenmin=3\interlinepenalty=10000\relax
The two metrics in Table~\ref{tab:b1} reveal distinct bottlenecks. WaveFront and LoopSpec commit relatively few tokens per pass. Both pipelines overlap drafting with verification, but they still extend each candidate sequence one token at a time. LoopFill can propose several tokens at once by using a shallow prediction to retrieve a matching continuation. The bottleneck then shifts to the time each pass takes. On both Ouro models, LoopFill commits more tokens per pass than DFlash on MATH-500 and MBPP+, yet it decodes more slowly. Consider greedy decoding on MATH-500 with Ouro-1.4B. LoopFill commits $6.37$ tokens per pass on average and achieves a $3.05\times$ speedup over AR. DFlash commits only $5.51$ tokens per pass, yet it achieves a $3.38\times$ speedup because each pass takes less time.\par\endgroup

\key{Takeaway 1}{At $B=1$, a single DFlash chain matches or exceeds the best loop-aware speedup across models, tasks, and decoding policies. Parallel drafting balances acceptance length and verification cost.}

\subsection{Continuous Batching}
\label{sec:batch}
\begingroup\lefthyphenmin=3\righthyphenmin=3\relax
For a service already using a loop-aware method, the gain from switching to a general-purpose drafter depends on how both approaches scale with batch size. The greedy decoding results in Tables~\ref{tab:b1} and~\ref{tab:four} reveal a pattern that speedup over AR alone would miss. On Ouro-2.6B at $B=1$, DFlash achieves a mean speedup of $5.21\times$ over AR, compared with $4.50\times$ for CopyLoop, the fastest loop-aware baseline. At $B=16$, DFlash retains a $4.32\times$ speedup, while LoopSpec now leads the loop-aware methods at $1.95\times$. Ouro-1.4B shows the same shift from CopyLoop to LoopSpec. On both models, the best speedup among the loop-aware baselines falls more sharply than DFlash's. The relative gain in throughput from switching to DFlash is therefore larger at $B=16$ than at $B=1$, even though DFlash's speedup over AR is smaller. At $B=4$ and $B=16$, both DFlash and DSpark deliver substantial throughput gains across all three models. More details can be seen in Appendix~\ref{app:batch}.\par\endgroup

\key{Takeaway 2}{Continuous batching can widen the lead of trained general-purpose drafters, especially where loop-aware baselines are strongest at low concurrency.}

\section{Further Analysis}
\subsection{Sequential Bottlenecks in Shallow Drafting}
\label{sec:accuracy}
\begingroup\lefthyphenmin=3\righthyphenmin=3\clubpenalties 3 10000 10000 0\relax
In Figure~\ref{fig:evidence}b, DFlash still outperforms the shallow pipeline on GSM8K even when first-pass predictions agree with the final pass over $90\%$ of the time. A natural explanation is that DFlash predicts longer multi-token continuations more accurately. To test this hypothesis, we replay greedy GSM8K traces from identical starting positions and count consecutive matches over the next seven tokens, stopping at the first mismatch. Figure~\ref{fig:prefix}a shows that DFlash matches all seven tokens more often on Inkling~2~Mini, while the two approaches are nearly tied on Ouro-1.4B. On Ouro-2.6B, the seven-token match rate is $69.1\%$ for shallow drafts and $57.8\%$ for DFlash. The order reverses in \mbox{Figure~\ref{fig:prefix}b}, where DFlash achieves a $5.38\times$ speedup compared with $3.14\times$ for LoopSpec. As Table~\ref{tab:b1} shows, DFlash commits $7.52$ tokens per equivalent pass, more than twice LoopSpec's $3.68$. Higher offline agreement, therefore, does not necessarily translate into faster decoding.\par\endgroup

\begingroup\lefthyphenmin=3\righthyphenmin=3\relax
Even perfect shallow predictions may leave much of the speed gap intact. The underlying constraint is a cross-token sequential dependency in LoopSpec's pipeline, where drafting the next token must wait for the shallow prediction of the preceding token, whereas DFlash proposes an entire block of candidate tokens in parallel. Let $g$ denote the mean number of tokens committed per request per equivalent full pass and $c$ the mean time per pass. We can then express the decoding speedup $S$ relative to AR as
\begin{equation}
S=\frac{g}{g_{\mathrm{AR}}}\cdot\frac{c_{\mathrm{AR}}}{c},
\label{eq:decomposition}
\end{equation}
where $g_{\mathrm{AR}}=1$ is the number of tokens committed per request in one AR pass and $c_{\mathrm{AR}}$ is the mean duration of an AR pass. Because cross-token dependencies allow at most one token per request to finish the final pass per recurrent step, LoopSpec's current pipeline satisfies $g\le R$ on an $R$-pass target. Holding its measured pass time fixed therefore caps speedup at $R\,c_{\mathrm{AR}}/c$, an upper bound that still falls below DFlash on seven of the eight single-request greedy Ouro workloads in Table~\ref{tab:b1}. On MBPP+ with Ouro-1.4B, the bound is $3.10\times$, just above DFlash's $3.05\times$. On Ouro-2.6B GSM8K, raising $g$ from $3.68$ to $4$ would lift LoopSpec only from $3.14\times$ to $3.41\times$, still requiring a $37\%$ reduction in pass time to reach DFlash's $5.38\times$. The value of an accurate draft ultimately depends on how many of its predictions can be verified together.\par\endgroup
\key{Takeaway 3}{Accurate shallow predictions alone do not guarantee fast decoding. Sequential dependencies limit how much of that accuracy can translate into speedup.}

\subsection{Scaling Behavior under Continuous Batching}
\label{sec:analysis}
\begin{figure}[t]
\centering
\includegraphics[width=\linewidth]{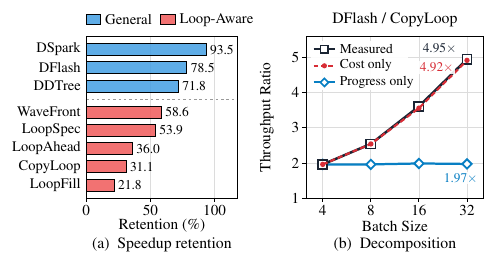}
\caption{Scaling under continuous batching across the twelve greedy workloads. (a)~Geometric-mean speedup retained from $B=4$ to $B=32$. (b)~Measured throughput ratio of DFlash to CopyLoop and two counterfactual estimates that hold either acceptance length ($g$) or pass time ($c$) at its $B=4$ value.}
\label{fig:cost}
\end{figure}

\begingroup\lefthyphenmin=3\righthyphenmin=3\relax
The advantage of general-purpose parallel drafters becomes more pronounced as concurrency increases. What allows these methods to retain a larger share of their speedup under continuous batching? Figure~\ref{fig:cost}a compares speedup retention from $B=4$ to $B=32$, defined as the geometric-mean speedup ratio across the twelve greedy workloads. At $B=32$, the three parallel configurations retain over $70\%$ of their $B=4$ speedup, with $71.8\%$ for DDTree, $78.5\%$ for DFlash, and $93.5\%$ for DSpark. Retention stays below $60\%$ for the five loop-aware baselines, ranging from $21.8\%$ for LoopFill to $58.6\%$ for WaveFront, with CopyLoop at $31.1\%$ and LoopSpec at $53.9\%$. Under Equation~\ref{eq:decomposition}, this gap must reflect either changing acceptance length $g$ or how computational cost per pass $c$ scales relative to AR.\par\endgroup
\begin{figure*}[t]
\centering
\includegraphics[width=\linewidth]{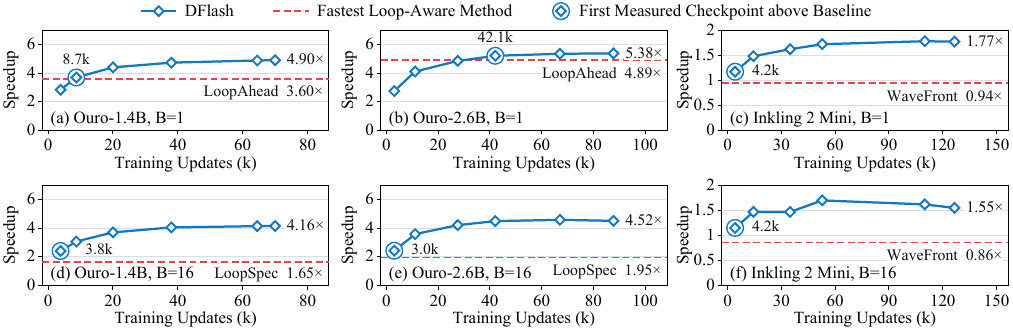}
\caption{DFlash speedup over AR on GSM8K. The red dashed line denotes the fastest loop-aware method in each panel. Circles mark the first measured checkpoint above the line. Labels at the ends of the blue curves give the final speedups.}
\label{fig:training}
\end{figure*}

\begingroup\lefthyphenmin=3\righthyphenmin=3\relax
Comparing DFlash directly with CopyLoop isolates which factor dominates. From $B=4$ to $B=32$, DFlash's geometric-mean throughput lead over CopyLoop grows from $1.96\times$ to $4.95\times$. Over the same range, the ratio of their mean acceptance lengths changes only from $1.34\times$ to $1.35\times$, while CopyLoop's cost per equivalent pass climbs from $1.46\times$ to $3.66\times$ that of DFlash. Counterfactual decomposition via Equation~\ref{eq:decomposition} illustrates this contrast in Figure~\ref{fig:cost}b. Fixing the $B=4$ pass-cost ratio and updating only acceptance length leaves the $B=32$ throughput ratio at $1.97\times$, whereas fixing the $B=4$ acceptance-length ratio and updating only pass cost yields $4.92\times$, reproducing nearly the entire gain. This divergence aligns with execution structure, as DFlash runs regular fixed-block verification while retrieval pipelines add lookup, shallow screening, and candidate expansion, though isolating operator costs requires kernel profiling.\par\endgroup
\key{Takeaway 4}{As batches grow, a slower rise in time per pass can widen the throughput lead of general-purpose parallel drafters over loop-aware baselines.}

\subsection{The Role of Draft Training}
\label{sec:training}
\begingroup\lefthyphenmin=3\righthyphenmin=3\widowpenalty=10000\clubpenalties 2 10000 0\relax
How early in training does DFlash gain a speed advantage? Figure~\ref{fig:training} tracks six DFlash checkpoints per model on GSM8K under greedy decoding. In each panel, the circle marks the earliest tested checkpoint to outperform the fastest loop-aware method. At $B=1$, we first observe a lead over LoopAhead at 8.7k updates on Ouro-1.4B and 42.1k on Ouro-2.6B. By the end of training, the margins reach $36\%$ and $10\%$, respectively. At $B=16$, even the earliest checkpoints tested, at 3.8k and 3.0k updates, outperform LoopSpec, the fastest loop-aware method on both Ouro models. Both final checkpoints deliver more than twice LoopSpec's throughput.

Panels (b) and (e) of Figure~\ref{fig:training} show why DFlash pulls ahead earlier on Ouro-2.6B. From $B=1$ to \mbox{$B=16$}, DFlash's speedup over AR declines at every checkpoint. The best loop-aware speedup falls more sharply, from $4.89\times$ to $1.95\times$, placing the baseline below the entire DFlash curve. At $B=1$, DFlash leads from the first tested checkpoint only on Inkling~2~Mini, ahead of AR and WaveFront at 4.2k updates. At $B=16$, it leads that early on all three models.\par\endgroup

\key{Takeaway 5}{At higher concurrency, a parallel drafter can gain a throughput advantage over the strongest loop-aware baseline much earlier in training.}

\subsection{The Potential of Per-Request Routing}
\label{sec:routing}
\begingroup\lefthyphenmin=3\righthyphenmin=3\widowpenalty=10000\clubpenalty=10000\relax
Since different loop-aware methods excel on different workloads, could per-request selection combine their strengths to match or exceed a parallel drafter? To assess the potential of per-request routing, we construct two zero-overhead oracles using greedy decoding traces from GSM8K at $B=1$. Knowing each decode time in advance without switching mid-generation, the first oracle chooses among the five loop-aware baselines, while the second also includes DFlash. Comparing the second oracle with DFlash alone isolates the potential gain from choosing a loop-aware method for selected requests.\par\endgroup

\begin{table}[t]
\centering
\caption{Speedup over AR on matched GSM8K outputs.}
\label{tab:routing}
\small
\begin{tabular*}{\linewidth}{@{\extracolsep{\fill}}lcc@{}}
\toprule
Policy & Ouro-1.4B & Ouro-2.6B \\
\midrule
LoopAhead & $3.72\times$ & $5.07\times$ \\
Loop-Aware Oracle & $3.85\times$ & $5.15\times$ \\
\midrule
DFlash & $5.07\times$ & $5.59\times$ \\
Oracle with DFlash & $5.09\times$ & $5.82\times$
\\
\bottomrule
\end{tabular*}
\end{table}
\begingroup\lefthyphenmin=3\righthyphenmin=3\widowpenalty=10000\clubpenalty=10000\relax
In Table~\ref{tab:routing}, choosing among the five loop-aware baselines improves on LoopAhead on both models. DFlash alone achieves a higher speedup, with modest gains from routing some requests to a loop-aware method. On Ouro-1.4B, a loop-aware baseline is faster on $5.3\%$ of requests, adding $0.4\%$ throughput. On Ouro-2.6B, that share rises to $31.6\%$. Even on these requests, however, ideal selection reduces total decoding time by only $11\%$, yielding a $4\%$ improvement in overall throughput. Given the modest savings per request, future work could explore how early loop predictions can guide parallel drafting.\par\endgroup

\key{Takeaway 6}{The potential of per-request routing depends as much on the time saved per request as on how often a faster alternative exists.}

\section{Conclusion}
\begingroup\lefthyphenmin=3\righthyphenmin=3\relax
Looped transformers create a natural opportunity for speculative decoding by exposing early predictions before the final pass. In revisiting speculative decoding on these models, we find that general-purpose parallel drafters developed for conventional transformers remain highly competitive across diverse tasks and serving conditions. Their effectiveness, even when shallow predictions are highly accurate, highlights that the practical value of early predictions depends on how effectively they can be translated into parallel progress within the available computational budget. Together, our findings establish well-trained general-purpose drafters as a strong baseline for future research and raise the question of how predictions from earlier passes might further enhance parallel drafting.\par\endgroup

\clearpage
\subsection*{The use of large language models}
During the final revision, we used a language model to correct grammatical errors and improve the clarity and flow of the manuscript. The authors take full responsibility for the study design, analyses, and conclusions.

\subsection*{Ethics statement}
This study uses public model releases and mathematics and programming benchmarks. The comparisons do not establish that generated programs are safe or that reasoning traces are correct.

\subsection*{Reproducibility statement}
\begingroup\lefthyphenmin=3\righthyphenmin=3\relax Section~\ref{sec:design} describes the models, tasks, and methods in the benchmark, and Section~\ref{sec:protocol} specifies the decoding settings and evaluation metrics. Appendix~\ref{app:impl} describes the sources of the model weights and the draft training procedure. Code to reproduce our results is available at \mbox{\href{https://github.com/sunshy-1/LoopedSpec-Bench}{https://github.com/sunshy-1/LoopedSpec-Bench}}.\par\endgroup

\clearpage
\appendix
\onecolumn
\section{Additional Related Work}
\label{app:related}
\begingroup\lefthyphenmin=3\righthyphenmin=3\relax
Sharing weights across depth lets a transformer perform more computation with a fixed set of parameters. The cost of that computation depends on which layers the model repeats, how often it repeats them, and what it retains from each pass.

\head{Looped Transformers}
The Universal Transformer recasts depth as a sequence of updates to the same token representations \citep{universal}. A token keeps its position in the sequence as it passes through the shared layers, while a second encoding tracks the step of the recurrence. This gives the model a way to distinguish successive passes. \citet{timestep} use the step encoding to modulate the size of each update. Relaxed Recursive Transformers allow the weights themselves to vary slightly across passes by learning a separate low-rank adjustment at each depth \citep{recursive}. The boundaries of the loop determine what information is available for an early prediction. In Ouro, a token traverses the full stack on every pass, and the model can read out a next-token distribution after each traversal \citep{ouro}. Inkling~2~Mini repeats only the middle layers. Each pass receives the output of the initial layers, and a learned gate controls how much information carries over from the preceding pass \citep{ink}. The distinction matters when comparing shallow predictions. By the end of the first pass, a token in Ouro has traversed every layer in the stack. In Inkling, the final layers sit outside the loop and process the result of the last pass.

\head{Efficient Inference in Looped Transformers}
An additional pass can correct an early mistake, but it can also overturn a correct prediction \citep{thinkhard}. This makes the choice of which tokens to revisit important for both accuracy and efficiency. Ouro learns a distribution over exit steps, while Think-at-Hard learns to identify tokens that the first pass is likely to predict incorrectly \citep{ouro,thinkhard}. In Mixture-of-Recursions, the decision to stop processing one token also affects the cost of processing others \citep{recursions}. At each depth, attention is restricted to the tokens that remain active. Each token that exits therefore shortens the context that subsequent passes attend to. For related approaches to adapting generation at inference time, see \citet{pld,copl,styleforge,psd,judi}. Even when every token completes the full loop, the model can save memory by storing less information per token across passes. The same attention layer produces a new set of keys and values on each pass, but much of the information they encode is shared. Looped Latent Attention stores a compact representation across passes and reconstructs the keys and values for each pass on demand \citep{lla}. LoopVQ exploits the same redundancy by quantizing channels jointly across passes \citep{loopvq}. Both reduce the size of the attention cache without shortening the loop.\par\endgroup

\section{Implementation Details}
\label{app:impl}
We obtain the target weights for Ouro-1.4B,\footnote{\,{\fontencoding{T1}\selectfont\href{https://huggingface.co/ByteDance/Ouro-1.4B/tree/574fa66cb8bf5abdc979642d01cf2b79b16bfab1}{https://huggingface.co/ByteDance/Ouro-1.4B}}} Ouro-2.6B\footnote{\,{\fontencoding{T1}\selectfont\href{https://huggingface.co/ByteDance/Ouro-2.6B/tree/1ed04250da1a9936042725d302e81c8fa2ab5abd}{https://huggingface.co/ByteDance/Ouro-2.6B}}} and Inkling~2~Mini\footnote{\,{\fontencoding{T1}\selectfont\href{https://huggingface.co/thinkingmachines/Inkling-2-Mini/tree/ed40e7da625f594fc9c4990f5f66be24873c22d7}{https://huggingface.co/thinkingmachines/Inkling-2-Mini}}} from Hugging Face. We use the published LoopAhead heads for Ouro-1.4B\footnote{\,{\fontencoding{T1}\selectfont\href{https://github.com/zixuan264/LoopAhead/tree/562719e77e944e9e3df2365a98dcd54c3b8cf51c/assets/heads/ouro_1p4b}{https://github.com/zixuan264/LoopAhead/tree/main/assets/heads/ouro\char95{}1p4b}}} and Ouro-2.6B\footnote{\,{\fontencoding{T1}\selectfont\href{https://github.com/zixuan264/LoopAhead/tree/562719e77e944e9e3df2365a98dcd54c3b8cf51c/assets/heads/ouro_2p6b}{https://github.com/zixuan264/LoopAhead/tree/main/assets/heads/ouro\char95{}2p6b}}} along with the DSpark weights bundled with Inkling~2~Mini\footnote{\,{\fontencoding{T1}\selectfont\href{https://huggingface.co/thinkingmachines/Inkling-2-Mini/blob/ed40e7da625f594fc9c4990f5f66be24873c22d7/mtp.safetensors}{https://huggingface.co/thinkingmachines/Inkling-2-Mini/blob/main/mtp.safetensors}}}. We train DFlash for all three targets, DSpark for both Ouro models and LoopAhead for Inkling~2~Mini. Download links for the weights we trained are available at \mbox{\href{https://github.com/sunshy-1/LoopedSpec-Bench}{https://github.com/sunshy-1/LoopedSpec-Bench}}.

\head{Draft Training}
We use SpecForge \citep{forge} to train DFlash and DSpark for up to ten epochs on each target's responses to Open-PerfectBlend prompts \citep{opb}. We stop early if, over three consecutive validation checks, mean accepted draft length varies by at most 0.10 tokens and first-token accuracy by at most 0.3 percentage points. For LoopAhead on Inkling~2~Mini, we group the last twelve validation checks after warmup into two windows of six. We stop when the window means differ by at most 0.02 tokens in acceptance length and 0.5\% in cross-entropy. We also check that acceptance length has stabilized near its peak. No validation check in the later window may exceed the previous best after warmup, and the window mean must remain within 0.05 tokens of that value.

\begin{samepage}
\head{Feature Extraction}
We count layers in execution order across passes, starting at one. On Ouro, DFlash and DSpark concatenate the same five hidden states per token. We extract them at depths 2, 25, 48, 71 and 94 for Ouro-1.4B and at depths 2, 49, 96, 143 and 190 for Ouro-2.6B. On Inkling~2~Mini, DFlash uses depths 2, 13, 24, 35 and 46, while DSpark combines the residual states at depths 5, 23 and 41 with the normalized output at depth 48.\par\end{samepage}

\section{Additional Results for Continuous Batching}
\label{app:batch}
On both Ouro models, the method with the highest mean speedup changes with batch size. As Tables~\ref{tab:four} and~\ref{tab:batch-g832} show, DDTree leads under greedy decoding at $B=4$ and $B=8$, while DSpark leads at $B=16$ and $B=32$. Switching to sampling with $T=1$ and $p=0.7$ preserves this pattern. At the level of individual tasks, the two decoding policies agree more often as batches grow. Comparing Table~\ref{tab:batch-s48} with the greedy results shows that the fastest method changes with the decoding policy in four of the twelve model and task combinations at $B=4$. At $B=8$, the only difference arises on GSM8K with Inkling~2~Mini. At $B=32$, switching from greedy decoding to sampling leaves the fastest method unchanged in all twelve cases, as Tables~\ref{tab:batch-g832} and~\ref{tab:batch-s1632} show. Under sampling, however, increasing the batch size from $B=4$ to $B=32$ changes which method is fastest in six of the twelve cases.

\newcommand{\batchresult}[5]{%
\par\noindent\begin{minipage}{\linewidth}
\captionsetup{skip=5pt}\captionof{table}{Summary of experimental results with continuous batching. Entries show speedup over AR under #1 at batch sizes $B=#2$ and $B=#3$. The \topval{best} and \nextval{second-best} speedups are highlighted for each target model.}\label{tab:batch-#4}
\centering
\fontsize{8}{10.0}\selectfont
\setlength{\tabcolsep}{2.25pt}\renewcommand{\arraystretch}{0.805}
\newcommand{\loads}{\makebox[3.25em]{$B=#2$} & \makebox[3.25em]{$B=#3$}}
\begin{tabular*}{\linewidth}{@{\extracolsep{\fill}}cl@{\hspace{8pt}}cc@{\hspace{9pt}}cc@{\hspace{9pt}}cc@{\hspace{9pt}}cc@{\hspace{9pt}}cc@{}}
\toprule
\multirow{2}{*}{\textbf{Target}}&\multirow{2}{*}{\textbf{Method}}&
\multicolumn{2}{@{}c@{\hspace{9pt}}}{\textbf{GSM8K}}&\multicolumn{2}{@{}c@{\hspace{9pt}}}{\textbf{MATH-500}}&
\multicolumn{2}{@{}c@{\hspace{9pt}}}{\textbf{HumanEval+}}&\multicolumn{2}{@{}c@{\hspace{9pt}}}{\textbf{MBPP+}}&\multicolumn{2}{c}{\textbf{Mean}}\\
\cmidrule(l{0pt}r{9pt}){3-4}\cmidrule(l{0pt}r{9pt}){5-6}\cmidrule(l{0pt}r{9pt}){7-8}\cmidrule(l{0pt}r{9pt}){9-10}\cmidrule{11-12}
&&\loads&\loads&\loads&\loads&\loads\\
\midrule
#5\\
\bottomrule
\end{tabular*}
\end{minipage}\par}

\begingroup
\setlength{\parskip}{0pt}
\setlength{\aboverulesep}{1pt}
\setlength{\belowrulesep}{1pt}
\renewcommand{\topval}[1]{{\setlength\fboxsep{0.6pt}\colorbox{first}{\textbf{#1}}}}
\renewcommand{\nextval}[1]{{\setlength\fboxsep{0.6pt}\colorbox{second}{\underline{#1}}}}
\medskip
\batchresult{greedy decoding}{8}{32}{g832}{\multirow{10}{*}{\shortstack[c]{Ouro\\1.4B}} & AR & 1.00\xt & 1.00\xt & 1.00\xt & 1.00\xt & 1.00\xt & 1.00\xt & 1.00\xt & 1.00\xt & 1.00\xt & 1.00\xt \\
 & WaveFront & 1.87\xt & 0.98\xt & 1.80\xt & 1.00\xt & 2.29\xt & 1.14\xt & 2.13\xt & 1.02\xt & 2.01\xt & 1.03\xt \\
 & LoopSpec & 2.03\xt & 1.06\xt & 1.91\xt & 1.05\xt & 2.38\xt & 1.20\xt & 2.26\xt & 1.07\xt & 2.14\xt & 1.09\xt \\
 & CopyLoop & 1.36\xt & 0.57\xt & 1.41\xt & 0.61\xt & 2.33\xt & 0.86\xt & 1.80\xt & 0.62\xt & 1.68\xt & 0.66\xt \\
 & LoopFill & 0.78\xt & 0.26\xt & 0.83\xt & 0.31\xt & 1.26\xt & 0.42\xt & 0.73\xt & 0.21\xt & 0.88\xt & 0.29\xt \\
 & LoopAhead & 1.45\xt & 0.62\xt & 1.23\xt & 0.56\xt & 1.24\xt & 0.48\xt & 1.04\xt & 0.42\xt & 1.23\xt & 0.51\xt \\
\cmidrule(l){2-12}
 & PLD & 0.75\xt & 0.31\xt & 0.83\xt & 0.36\xt & 1.63\xt & 0.62\xt & 0.87\xt & 0.34\xt & 0.97\xt & 0.39\xt \\
 & DFlash & \topval{4.57\xt} & 3.39\xt & 3.13\xt & 2.58\xt & \topval{6.58\xt} & \topval{4.88\xt} & 2.81\xt & 1.98\xt & \nextval{4.03\xt} & 3.03\xt \\
 & DDTree & \nextval{4.50\xt} & \nextval{3.40\xt} & \nextval{3.42\xt} & \nextval{2.59\xt} & \nextval{6.39\xt} & \nextval{4.69\xt} & \nextval{3.10\xt} & \nextval{2.15\xt} & \topval{4.18\xt} & \nextval{3.07\xt} \\
 & DSpark & 4.04\xt & \topval{3.68\xt} & \topval{3.76\xt} & \topval{3.47\xt} & 4.93\xt & 4.27\xt & \topval{3.29\xt} & \topval{2.82\xt} & 3.96\xt & \topval{3.52\xt} \\
\midrule
\multirow{10}{*}{\shortstack[c]{Ouro\\2.6B}} & AR & 1.00\xt & 1.00\xt & 1.00\xt & 1.00\xt & 1.00\xt & 1.00\xt & 1.00\xt & 1.00\xt & 1.00\xt & 1.00\xt \\
 & WaveFront & 2.22\xt & 1.13\xt & 1.92\xt & 1.10\xt & 2.45\xt & 1.24\xt & 2.30\xt & 1.16\xt & 2.21\xt & 1.16\xt \\
 & LoopSpec & 2.30\xt & 1.18\xt & 1.89\xt & 1.08\xt & 2.45\xt & 1.27\xt & 2.50\xt & 1.23\xt & 2.27\xt & 1.19\xt \\
 & CopyLoop & 1.86\xt & 0.76\xt & 1.71\xt & 0.81\xt & 2.69\xt & 1.05\xt & 2.24\xt & 0.75\xt & 2.09\xt & 0.83\xt \\
 & LoopFill & 1.10\xt & 0.36\xt & 1.16\xt & 0.46\xt & 1.52\xt & 0.52\xt & 0.97\xt & 0.29\xt & 1.17\xt & 0.40\xt \\
 & LoopAhead & 1.89\xt & 0.78\xt & 1.24\xt & 0.56\xt & 1.53\xt & 0.61\xt & 1.42\xt & 0.54\xt & 1.50\xt & 0.62\xt \\
\cmidrule(l){2-12}
 & PLD & 0.79\xt & 0.30\xt & 0.76\xt & 0.32\xt & 1.52\xt & 0.60\xt & 0.93\xt & 0.37\xt & 0.96\xt & 0.38\xt \\
 & DFlash & \nextval{4.97\xt} & \nextval{3.73\xt} & 3.98\xt & 3.23\xt & \topval{6.66\xt} & \topval{5.09\xt} & 3.54\xt & 2.52\xt & \nextval{4.65\xt} & \nextval{3.53\xt} \\
 & DDTree & \topval{5.07\xt} & 3.66\xt & \nextval{4.32\xt} & \nextval{3.26\xt} & \nextval{6.27\xt} & \nextval{4.83\xt} & \topval{3.84\xt} & \nextval{2.59\xt} & \topval{4.79\xt} & 3.50\xt \\
 & DSpark & 4.58\xt & \topval{3.93\xt} & \topval{4.63\xt} & \topval{4.47\xt} & 4.92\xt & 4.31\xt & \nextval{3.75\xt} & \topval{3.24\xt} & 4.45\xt & \topval{3.96\xt} \\
\midrule
\multirow{10}{*}{\shortstack[c]{Inkling\\2 Mini}} & AR & 1.00\xt & 1.00\xt & 1.00\xt & 1.00\xt & 1.00\xt & 1.00\xt & 1.00\xt & 1.00\xt & 1.00\xt & 1.00\xt \\
 & WaveFront & 0.70\xt & 0.70\xt & 0.68\xt & 0.67\xt & 0.71\xt & 0.72\xt & 0.66\xt & 0.69\xt & 0.69\xt & 0.69\xt \\
 & LoopSpec & 0.68\xt & 0.56\xt & 0.68\xt & 0.54\xt & 0.68\xt & 0.59\xt & 0.64\xt & 0.56\xt & 0.67\xt & 0.56\xt \\
 & CopyLoop & 0.45\xt & 0.23\xt & 0.41\xt & 0.20\xt & 0.42\xt & 0.23\xt & 0.42\xt & 0.23\xt & 0.42\xt & 0.22\xt \\
 & LoopFill & 0.28\xt & 0.14\xt & 0.25\xt & 0.13\xt & 0.29\xt & 0.15\xt & 0.25\xt & 0.13\xt & 0.27\xt & 0.14\xt \\
 & LoopAhead & 0.25\xt & 0.22\xt & 0.23\xt & 0.20\xt & 0.22\xt & 0.19\xt & 0.22\xt & 0.21\xt & 0.23\xt & 0.20\xt \\
\cmidrule(l){2-12}
 & PLD & 0.52\xt & 0.28\xt & 0.43\xt & 0.23\xt & 0.55\xt & 0.30\xt & 0.48\xt & 0.26\xt & 0.49\xt & 0.27\xt \\
 & DFlash & \nextval{1.58\xt} & \topval{1.62\xt} & 1.26\xt & \nextval{1.26\xt} & 1.28\xt & \nextval{1.43\xt} & 1.17\xt & 1.26\xt & 1.31\xt & \nextval{1.38\xt} \\
 & DDTree & \topval{1.61\xt} & 1.50\xt & \nextval{1.33\xt} & 1.19\xt & \nextval{1.39\xt} & 1.32\xt & \nextval{1.29\xt} & \nextval{1.29\xt} & \nextval{1.40\xt} & 1.32\xt \\
 & DSpark & 1.48\xt & \nextval{1.57\xt} & \topval{1.49\xt} & \topval{1.47\xt} & \topval{1.73\xt} & \topval{1.61\xt} & \topval{1.52\xt} & \topval{1.39\xt} & \topval{1.55\xt} & \topval{1.51\xt}
}
\begin{table}[p]
\setlength{\parskip}{0pt}
\batchresult{sampling-based decoding}{4}{8}{s48}{\multirow{10}{*}{\shortstack[c]{Ouro\\1.4B}} & AR & 1.00\xt & 1.00\xt & 1.00\xt & 1.00\xt & 1.00\xt & 1.00\xt & 1.00\xt & 1.00\xt & 1.00\xt & 1.00\xt \\
 & WaveFront & 1.76\xt & 1.58\xt & 1.74\xt & 1.53\xt & 2.23\xt & 1.94\xt & 1.91\xt & 1.69\xt & 1.90\xt & 1.68\xt \\
 & LoopSpec & 2.04\xt & 1.72\xt & 1.94\xt & 1.60\xt & 2.38\xt & 2.05\xt & 2.20\xt & 1.81\xt & 2.13\xt & 1.79\xt \\
 & CopyLoop & 1.86\xt & 1.29\xt & 1.84\xt & 1.18\xt & 3.06\xt & 1.96\xt & 1.90\xt & 1.42\xt & 2.11\xt & 1.43\xt \\
 & LoopFill & 1.25\xt & 0.69\xt & 1.36\xt & 0.74\xt & 2.02\xt & 1.08\xt & 1.31\xt & 0.66\xt & 1.46\xt & 0.78\xt \\
 & LoopAhead & 1.62\xt & 1.43\xt & 1.59\xt & 1.34\xt & 1.86\xt & 1.60\xt & 1.64\xt & 1.45\xt & 1.67\xt & 1.45\xt \\
\cmidrule(l){2-12}
 & PLD & 1.07\xt & 0.72\xt & 1.02\xt & 0.71\xt & 1.86\xt & 1.42\xt & 0.96\xt & 0.83\xt & 1.18\xt & 0.88\xt \\
 & DFlash & \topval{4.55\xt} & \topval{3.84\xt} & 2.90\xt & 2.77\xt & \topval{6.26\xt} & \topval{5.70\xt} & 2.87\xt & 2.57\xt & \nextval{3.92\xt} & \nextval{3.53\xt} \\
 & DDTree & \nextval{4.43\xt} & \nextval{3.81\xt} & \nextval{3.29\xt} & \nextval{2.97\xt} & \nextval{6.16\xt} & \nextval{5.42\xt} & \topval{3.19\xt} & \nextval{2.72\xt} & \topval{4.11\xt} & \topval{3.59\xt} \\
 & DSpark & 3.64\xt & 3.60\xt & \topval{3.39\xt} & \topval{3.28\xt} & 4.53\xt & 4.40\xt & \nextval{2.93\xt} & \topval{2.96\xt} & 3.58\xt & 3.52\xt \\
\midrule
\multirow{10}{*}{\shortstack[c]{Ouro\\2.6B}} & AR & 1.00\xt & 1.00\xt & 1.00\xt & 1.00\xt & 1.00\xt & 1.00\xt & 1.00\xt & 1.00\xt & 1.00\xt & 1.00\xt \\
 & WaveFront & 2.10\xt & 1.91\xt & 2.02\xt & 1.70\xt & 2.58\xt & 2.29\xt & 2.27\xt & 2.06\xt & 2.23\xt & 1.98\xt \\
 & LoopSpec & 2.29\xt & 2.02\xt & 2.14\xt & 1.81\xt & 2.69\xt & 2.40\xt & 2.46\xt & 2.24\xt & 2.39\xt & 2.11\xt \\
 & CopyLoop & 2.46\xt & 1.64\xt & 2.45\xt & 1.58\xt & 3.83\xt & 2.40\xt & 2.47\xt & 1.94\xt & 2.75\xt & 1.86\xt \\
 & LoopFill & 1.69\xt & 0.93\xt & 1.76\xt & 0.99\xt & 2.62\xt & 1.45\xt & 1.77\xt & 0.90\xt & 1.93\xt & 1.05\xt \\
 & LoopAhead & 2.01\xt & 1.77\xt & 1.97\xt & 1.64\xt & 2.31\xt & 2.07\xt & 2.18\xt & 1.83\xt & 2.11\xt & 1.82\xt \\
\cmidrule(l){2-12}
 & PLD & 1.08\xt & 0.72\xt & 1.00\xt & 0.71\xt & 1.72\xt & 1.46\xt & 1.01\xt & 0.89\xt & 1.17\xt & 0.90\xt \\
 & DFlash & \nextval{4.57\xt} & \nextval{4.08\xt} & 3.49\xt & 3.45\xt & \nextval{6.07\xt} & \topval{5.72\xt} & \nextval{3.55\xt} & 3.35\xt & \nextval{4.31\xt} & \nextval{4.05\xt} \\
 & DDTree & \topval{4.60\xt} & \topval{4.22\xt} & \nextval{3.66\xt} & \nextval{3.53\xt} & \topval{6.17\xt} & \nextval{5.37\xt} & \topval{3.73\xt} & \topval{3.48\xt} & \topval{4.44\xt} & \topval{4.08\xt} \\
 & DSpark & 3.63\xt & 3.82\xt & \topval{4.14\xt} & \topval{4.16\xt} & 4.59\xt & 4.53\xt & 3.50\xt & \nextval{3.42\xt} & 3.94\xt & 3.96\xt \\
\midrule
\multirow{10}{*}{\shortstack[c]{Inkling\\2 Mini}} & AR & 1.00\xt & 1.00\xt & 1.00\xt & 1.00\xt & 1.00\xt & 1.00\xt & 1.00\xt & 1.00\xt & 1.00\xt & 1.00\xt \\
 & WaveFront & 0.67\xt & 0.60\xt & 0.68\xt & 0.64\xt & 0.68\xt & 0.60\xt & 0.68\xt & 0.60\xt & 0.68\xt & 0.61\xt \\
 & LoopSpec & 0.66\xt & 0.57\xt & 0.66\xt & 0.61\xt & 0.66\xt & 0.57\xt & 0.65\xt & 0.58\xt & 0.66\xt & 0.58\xt \\
 & CopyLoop & 0.46\xt & 0.38\xt & 0.44\xt & 0.36\xt & 0.42\xt & 0.32\xt & 0.43\xt & 0.37\xt & 0.44\xt & 0.36\xt \\
 & LoopFill & 0.42\xt & 0.24\xt & 0.39\xt & 0.23\xt & 0.41\xt & 0.24\xt & 0.39\xt & 0.23\xt & 0.40\xt & 0.23\xt \\
 & LoopAhead & 0.58\xt & 0.51\xt & 0.59\xt & 0.53\xt & 0.57\xt & 0.50\xt & 0.58\xt & 0.51\xt & 0.58\xt & 0.51\xt \\
\cmidrule(l){2-12}
 & PLD & 0.55\xt & 0.49\xt & 0.47\xt & 0.39\xt & 0.55\xt & 0.47\xt & 0.52\xt & 0.45\xt & 0.52\xt & 0.45\xt \\
 & DFlash & 1.51\xt & 1.37\xt & 1.26\xt & 1.26\xt & 1.24\xt & 1.07\xt & 1.18\xt & 1.04\xt & 1.29\xt & 1.18\xt \\
 & DDTree & \topval{1.76\xt} & \nextval{1.40\xt} & \nextval{1.44\xt} & \nextval{1.30\xt} & \nextval{1.36\xt} & \nextval{1.21\xt} & \nextval{1.35\xt} & \nextval{1.13\xt} & \nextval{1.47\xt} & \nextval{1.26\xt} \\
 & DSpark & \nextval{1.53\xt} & \topval{1.49\xt} & \topval{1.47\xt} & \topval{1.35\xt} & \topval{1.44\xt} & \topval{1.42\xt} & \topval{1.47\xt} & \topval{1.43\xt} & \topval{1.48\xt} & \topval{1.42\xt}
}
\vspace{9pt}
\batchresult{sampling-based decoding}{16}{32}{s1632}{\multirow{10}{*}{\shortstack[c]{Ouro\\1.4B}} & AR & 1.00\xt & 1.00\xt & 1.00\xt & 1.00\xt & 1.00\xt & 1.00\xt & 1.00\xt & 1.00\xt & 1.00\xt & 1.00\xt \\
 & WaveFront & 1.35\xt & 0.86\xt & 1.35\xt & 0.86\xt & 1.70\xt & 0.99\xt & 1.47\xt & 0.86\xt & 1.46\xt & 0.89\xt \\
 & LoopSpec & 1.38\xt & 0.88\xt & 1.43\xt & 0.93\xt & 1.70\xt & 1.02\xt & 1.46\xt & 0.86\xt & 1.49\xt & 0.92\xt \\
 & CopyLoop & 0.80\xt & 0.49\xt & 0.78\xt & 0.52\xt & 1.21\xt & 0.75\xt & 0.84\xt & 0.54\xt & 0.89\xt & 0.57\xt \\
 & LoopFill & 0.39\xt & 0.24\xt & 0.44\xt & 0.29\xt & 0.63\xt & 0.38\xt & 0.35\xt & 0.20\xt & 0.44\xt & 0.27\xt \\
 & LoopAhead & 1.14\xt & 0.73\xt & 1.20\xt & 0.76\xt & 1.39\xt & 0.81\xt & 1.21\xt & 0.65\xt & 1.23\xt & 0.74\xt \\
\cmidrule(l){2-12}
 & PLD & 0.44\xt & 0.29\xt & 0.48\xt & 0.33\xt & 0.82\xt & 0.57\xt & 0.47\xt & 0.33\xt & 0.53\xt & 0.37\xt \\
 & DFlash & \topval{3.64\xt} & \nextval{2.98\xt} & 2.69\xt & 2.31\xt & \topval{5.28\xt} & \topval{4.34\xt} & 2.32\xt & 1.83\xt & \nextval{3.31\xt} & \nextval{2.72\xt} \\
 & DDTree & 3.33\xt & 2.59\xt & \nextval{2.81\xt} & \nextval{2.38\xt} & \nextval{4.83\xt} & \nextval{3.92\xt} & \nextval{2.33\xt} & \nextval{1.85\xt} & 3.20\xt & 2.59\xt \\
 & DSpark & \nextval{3.45\xt} & \topval{3.22\xt} & \topval{3.44\xt} & \topval{3.25\xt} & 4.37\xt & 3.85\xt & \topval{2.82\xt} & \topval{2.50\xt} & \topval{3.48\xt} & \topval{3.17\xt} \\
\midrule
\multirow{10}{*}{\shortstack[c]{Ouro\\2.6B}} & AR & 1.00\xt & 1.00\xt & 1.00\xt & 1.00\xt & 1.00\xt & 1.00\xt & 1.00\xt & 1.00\xt & 1.00\xt & 1.00\xt \\
 & WaveFront & 1.62\xt & 1.06\xt & 1.49\xt & 1.07\xt & 2.00\xt & 1.16\xt & 1.74\xt & 1.07\xt & 1.70\xt & 1.09\xt \\
 & LoopSpec & 1.67\xt & 1.12\xt & 1.50\xt & 1.06\xt & 2.05\xt & 1.17\xt & 1.88\xt & 1.08\xt & 1.76\xt & 1.11\xt \\
 & CopyLoop & 1.02\xt & 0.68\xt & 1.04\xt & 0.80\xt & 1.50\xt & 0.94\xt & 1.13\xt & 0.75\xt & 1.16\xt & 0.79\xt \\
 & LoopFill & 0.54\xt & 0.35\xt & 0.62\xt & 0.43\xt & 0.73\xt & 0.46\xt & 0.48\xt & 0.29\xt & 0.59\xt & 0.38\xt \\
 & LoopAhead & 1.49\xt & 0.97\xt & 1.40\xt & 0.93\xt & 1.73\xt & 1.04\xt & 1.51\xt & 0.89\xt & 1.53\xt & 0.96\xt \\
\cmidrule(l){2-12}
 & PLD & 0.45\xt & 0.30\xt & 0.52\xt & 0.35\xt & 0.84\xt & 0.52\xt & 0.53\xt & 0.37\xt & 0.57\xt & 0.38\xt \\
 & DFlash & \topval{3.81\xt} & 2.99\xt & 3.20\xt & \nextval{3.18\xt} & \topval{5.23\xt} & \topval{4.00\xt} & \nextval{3.02\xt} & 2.36\xt & \nextval{3.73\xt} & \nextval{3.08\xt} \\
 & DDTree & \nextval{3.77\xt} & \nextval{3.14\xt} & \nextval{3.30\xt} & 3.07\xt & \nextval{4.94\xt} & 3.86\xt & 2.98\xt & \nextval{2.41\xt} & 3.68\xt & \nextval{3.08\xt} \\
 & DSpark & 3.63\xt & \topval{3.49\xt} & \topval{3.91\xt} & \topval{4.10\xt} & 4.36\xt & \nextval{3.89\xt} & \topval{3.41\xt} & \topval{2.99\xt} & \topval{3.81\xt} & \topval{3.59\xt} \\
\midrule
\multirow{10}{*}{\shortstack[c]{Inkling\\2 Mini}} & AR & 1.00\xt & 1.00\xt & 1.00\xt & 1.00\xt & 1.00\xt & 1.00\xt & 1.00\xt & 1.00\xt & 1.00\xt & 1.00\xt \\
 & WaveFront & 0.74\xt & 0.65\xt & 0.75\xt & 0.64\xt & 0.74\xt & 0.66\xt & 0.74\xt & 0.60\xt & 0.74\xt & 0.64\xt \\
 & LoopSpec & 0.71\xt & 0.48\xt & 0.72\xt & 0.47\xt & 0.69\xt & 0.49\xt & 0.69\xt & 0.46\xt & 0.70\xt & 0.47\xt \\
 & CopyLoop & 0.32\xt & 0.21\xt & 0.29\xt & 0.19\xt & 0.27\xt & 0.19\xt & 0.31\xt & 0.20\xt & 0.30\xt & 0.20\xt \\
 & LoopFill & 0.20\xt & 0.13\xt & 0.19\xt & 0.12\xt & 0.20\xt & 0.13\xt & 0.20\xt & 0.12\xt & 0.20\xt & 0.12\xt \\
 & LoopAhead & 0.63\xt & 0.43\xt & 0.62\xt & 0.42\xt & 0.60\xt & 0.42\xt & 0.62\xt & 0.40\xt & 0.62\xt & 0.42\xt \\
\cmidrule(l){2-12}
 & PLD & 0.42\xt & 0.26\xt & 0.34\xt & 0.22\xt & 0.39\xt & 0.25\xt & 0.39\xt & 0.23\xt & 0.38\xt & 0.24\xt \\
 & DFlash & \nextval{1.38\xt} & \topval{1.63\xt} & 1.18\xt & \nextval{1.28\xt} & \nextval{1.26\xt} & \nextval{1.18\xt} & 1.23\xt & \nextval{1.13\xt} & \nextval{1.26\xt} & \nextval{1.29\xt} \\
 & DDTree & 1.35\xt & \nextval{1.43\xt} & \nextval{1.20\xt} & 0.99\xt & 1.16\xt & 1.16\xt & \nextval{1.28\xt} & 1.06\xt & 1.25\xt & 1.15\xt \\
 & DSpark & \topval{1.77\xt} & 1.34\xt & \topval{1.61\xt} & \topval{1.42\xt} & \topval{1.53\xt} & \topval{1.41\xt} & \topval{1.64\xt} & \topval{1.23\xt} & \topval{1.64\xt} & \topval{1.35\xt}
}
\end{table}
\endgroup

\section{Draft Quality During Training}
\label{app:validation}
\noindent\begin{minipage}[c]{.383\linewidth}
Section~\ref{sec:training} traces DFlash's speedup over the course of training. Figure~\ref{fig:validation} shows how the drafts themselves evolve. On both Ouro models, DFlash predicts the first token more accurately and matches longer prefixes on average. On Ouro-2.6B, for example, the mean accepted length grows from $7.44$ tokens at 19.2k updates to $8.42$ at the final checkpoint. We next track how often a draft matches the reference through each successive position.
\end{minipage}\hfill
\begin{minipage}[c]{.595\linewidth}
\centering
\includegraphics[width=\linewidth]{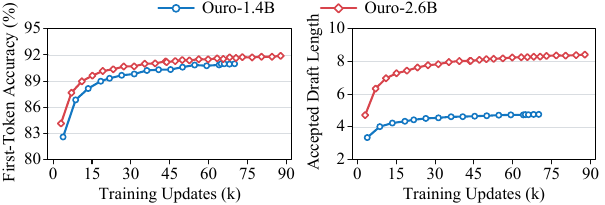}\par
\captionsetup{skip=3pt}
\captionof{figure}{DFlash validation curves. The right panel counts consecutive matches over the first 7 draft positions on Ouro-1.4B and all 15 on Ouro-2.6B.}
\label{fig:validation}
\end{minipage}\par

\clearpage
\noindent\begin{minipage}[c]{.383\linewidth}
Figure~\ref{fig:positions} shows how training extends the reach of a single parallel drafting step on Ouro-1.4B. At 3.8k updates, the share of drafts that still match the reference falls below half just after the third token. By 31.3k updates, it stays above half through the sixth. The median matching prefix thus doubles while the number of tokens proposed in parallel remains fixed at 15. The five intermediate curves trace a steady rise in acceptance at every position, with the largest increase between the first two checkpoints. The improvement extends to the very end of the draft, where the share of complete matches rises from $3.4\%$ to $22.8\%$.
\end{minipage}\hfill
\begin{minipage}[c]{.595\linewidth}
\centering
\includegraphics[width=\linewidth]{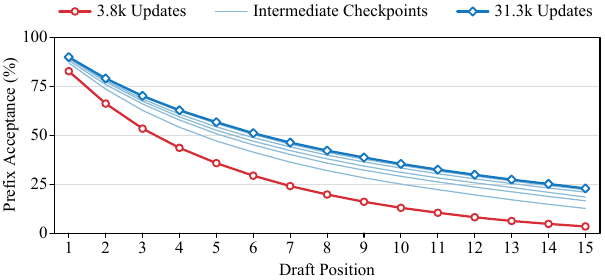}\par
\captionsetup{skip=3pt}
\captionof{figure}{DFlash prefix acceptance on Ouro-1.4B. At position $k$, each curve shows the share of drafts matching the first $k$ reference tokens. The last position above $50\%$ gives the median matching length.}
\label{fig:positions}
\end{minipage}\par

\section{Decode Throughput under Continuous Batching}
\label{app:throughput}
Figures~\ref{fig:tps-gsm8k} through~\ref{fig:tps-mbpp} report aggregate decode throughput across all active requests. The dashed lines mark AR throughput for each model. As batches grow, a smaller speedup over AR can still translate into a larger gain in tokens per second. Consider greedy decoding on GSM8K with Ouro-1.4B. Increasing the batch size from $B=16$ to $B=32$ raises DFlash throughput by over 1,100 tokens per second, nearly twice the increase for AR. Since AR starts from a much lower baseline, its throughput grows faster in percentage terms, reducing DFlash's speedup from $4.16\times$ to $3.39\times$. The same increase in batch size widens the absolute throughput gap between DFlash and AR on both Ouro models across all four tasks and both decoding policies. DDTree and DSpark follow the same pattern. At $B=16$, all three parallel drafters already generate more tokens per second than LoopSpec, a strong loop-aware baseline under continuous batching. Their lead widens at $B=32$.

At $B=16$ and $B=32$, DFlash, DDTree and DSpark achieve higher speedups than the five loop-aware baselines in our benchmark. For each of the three methods, the mean speedup over AR across models and tasks exceeds $2\times$. These general-purpose parallel drafters already have higher mean speedups at $B=4$, and they retain a larger share of those speedups as batches grow. By $B=32$, each retains more than two-thirds of its initial speedup under both greedy and sampling-based decoding, compared with at most $60\%$ for the loop-aware baselines.

\medskip
\par\noindent\begin{minipage}{\linewidth}
\centering
\includegraphics[width=\linewidth]{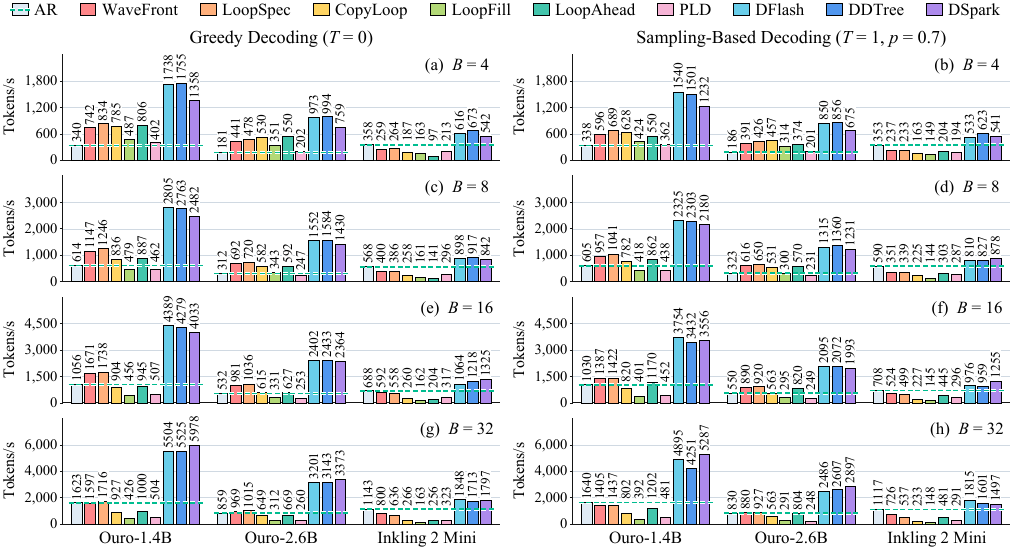}\par
\captionsetup{skip=4pt}
\captionof{figure}{Decode throughput on GSM8K under continuous batching.}
\label{fig:tps-gsm8k}
\end{minipage}\par
\clearpage
\vspace*{\fill}
\par\noindent\begin{minipage}{\linewidth}
\centering
\includegraphics[width=\linewidth]{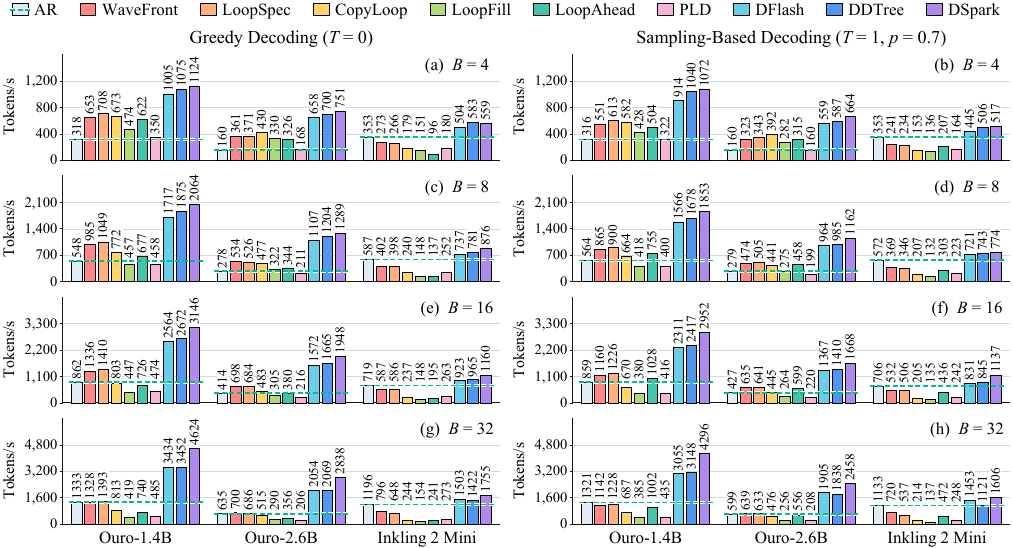}\par
\captionsetup{skip=4pt}
\captionof{figure}{Decode throughput on MATH-500 under continuous batching.}
\label{fig:tps-math500}
\end{minipage}\par
\vspace{18pt}
\par\noindent\begin{minipage}{\linewidth}
\centering
\includegraphics[width=\linewidth]{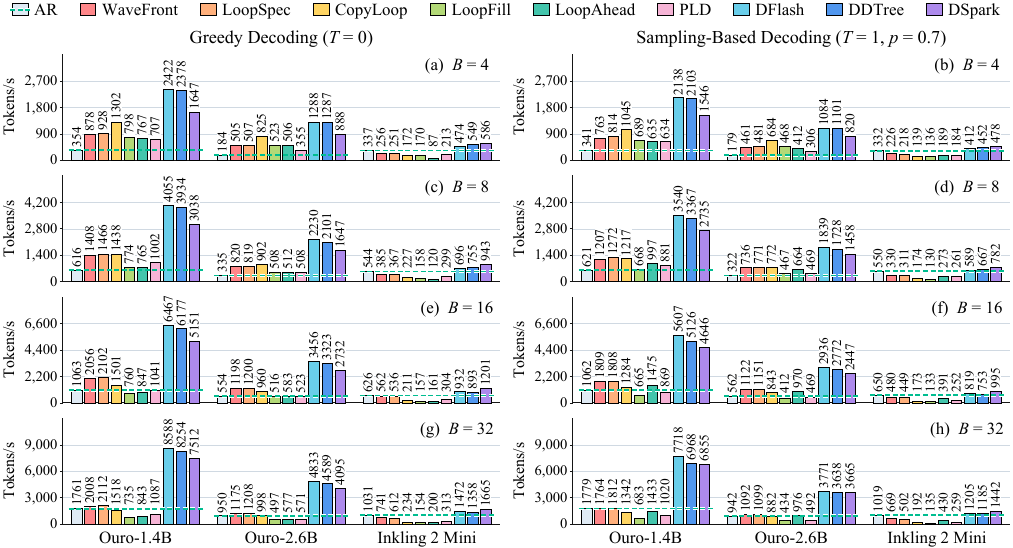}\par
\captionsetup{skip=4pt}
\captionof{figure}{Decode throughput on HumanEval+ under continuous batching.}
\label{fig:tps-humaneval}
\end{minipage}\par
\vspace*{\fill}
\clearpage
\par\noindent\begin{minipage}{\linewidth}
\centering
\includegraphics[width=\linewidth]{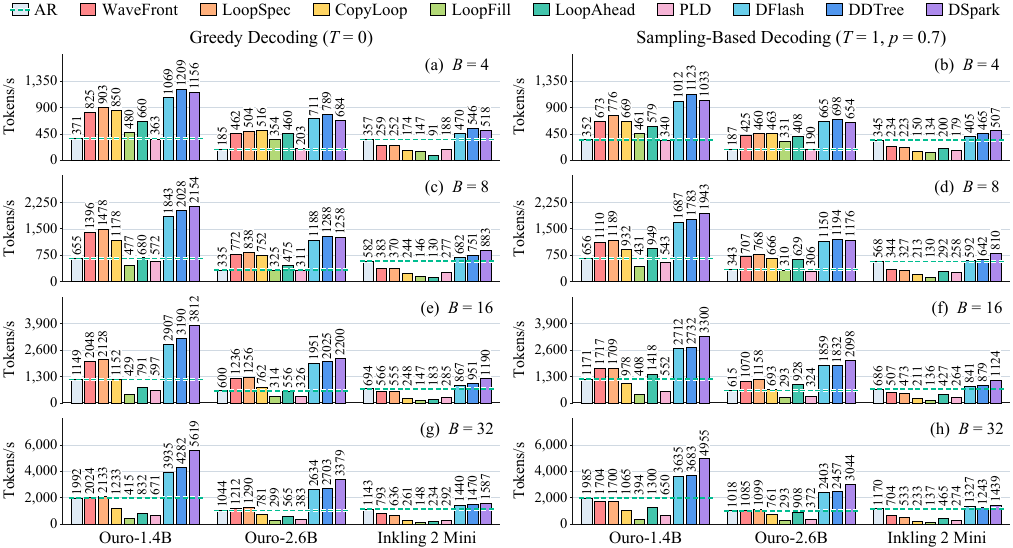}\par
\captionsetup{skip=4pt}
\captionof{figure}{Decode throughput on MBPP+ under continuous batching.}
\label{fig:tps-mbpp}
\end{minipage}\par

\section{Complementarity of Shallow and Parallel Drafts}
\label{app:complementarity}
To see whether the shallow draft and DFlash succeed at the same positions, we replay each model's greedy GSM8K responses. Every four tokens, we compare the model's first-pass predictions and DFlash's proposals against the same seven-token window. For each draft, we count consecutive matches from the start of the window up to the first error.

\medskip
\noindent\begin{minipage}{\linewidth}
\centering
\includegraphics[width=\linewidth]{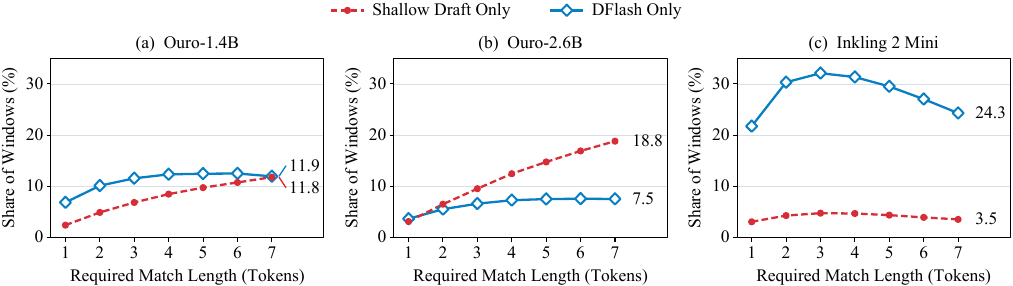}\par
\captionsetup{skip=4pt}
\captionof{figure}{Share of all GSM8K windows in which only the shallow draft (red) or only DFlash (blue) matches the required prefix. If the shallow draft matches five tokens and DFlash three, the window counts toward red only at lengths four and five.}
\label{fig:complementarity}
\end{minipage}\par

On Ouro-1.4B, each draft matches all seven tokens in about $56\%$ of windows, as shown in Figure~\ref{fig:prefix}a. Yet in nearly one window in four, only one draft succeeds. The rightmost points in Figure~\ref{fig:complementarity}a show the split. In $11.8\%$ of windows, only the shallow draft matches all seven tokens. In another $11.9\%$, only DFlash does. On Ouro-2.6B, more of these matches come from the shallow draft, while on Inkling~2~Mini more come from DFlash.

For windows where DFlash falls short of seven tokens, we also compare how far each draft gets. The shallow draft matches a longer prefix in $39.2\%$ of cases on Ouro-1.4B, $55.2\%$ on Ouro-2.6B, and $16.6\%$ on Inkling~2~Mini.

Even ideal per-request routing offers little gain over DFlash in Section~\ref{sec:routing}. Early recurrent predictions could instead supply alternative continuations at selected positions within a request. The challenge lies in translating these complementary predictions into additional decoding progress without sacrificing the efficiency of parallel drafting.

\clearpage
\section{The Predictive Value of Repeated Contexts}
\label{app:copycontext}
Figure~\ref{fig:evidence}c tracks how often text recurs, yet repeated context does not ensure that the following tokens will also repeat. A function name, for instance, often appears with different arguments at each call. To test how reliably repeated spans predict what follows, we replay CopyLoop's greedy responses at $B=1$ across positions with at least six tokens remaining. CopyLoop retrieves up to six tokens using at most the last four tokens, and we check offline before screening whether the first three copied tokens match the continuation. Independently, we record the longest matching span ending at each position from earlier in the prompt or response and use its length to group positions in Figure~\ref{fig:copycontext}.

\medskip
\noindent\begin{minipage}{\linewidth}
\centering
\includegraphics[width=\linewidth]{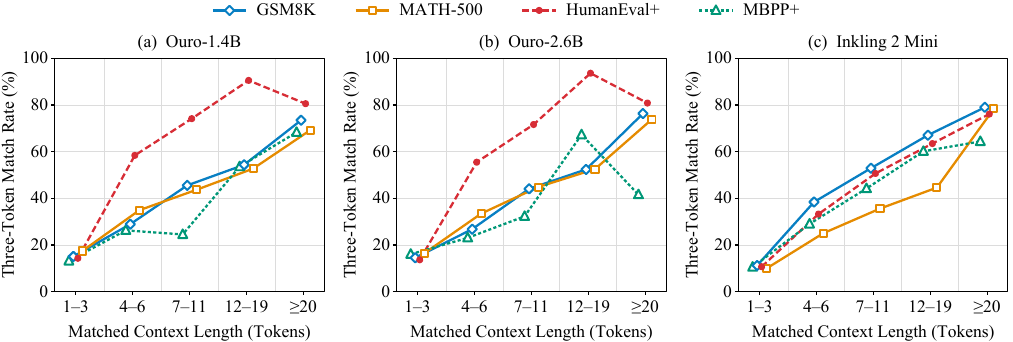}\par
\captionsetup{skip=4pt}
\captionof{figure}{Offline three-token copy accuracy grouped by matched context length. Each point reports the share of positions in a length range where the first three tokens retrieved by CopyLoop match the recorded continuation before shallow screening.}
\label{fig:copycontext}
\end{minipage}\par

Figure~\ref{fig:copycontext} shows that copy accuracy generally rises with matched context length, though not at every step. On HumanEval+, for example, accuracy peaks at 12--19 tokens on both Ouro models. We compare matches of four to six tokens with those of seven tokens or more. CopyLoop uses at most four tokens for lookup in either group. Across all twelve model-task pairs, the first three copied tokens are more likely to match the continuation in the longer group.

\medskip
\noindent\begin{minipage}{\linewidth}
\captionsetup{skip=5pt}
\captionof{table}{Frequency and offline reliability of long matches spanning at least seven tokens. The final two columns separate three-token copy accuracy given a long match from the share of all eligible positions satisfying both conditions.}
\label{tab:copycontext}
\centering
\small
\setlength{\tabcolsep}{4pt}
\renewcommand{\arraystretch}{1.08}
\begin{tabular*}{\linewidth}{@{\extracolsep{\fill}}llrccc@{}}
\toprule
\multirow{2}{*}{\textbf{Target}} & \multirow{2}{*}{\textbf{Dataset}} & \multirow{2}{*}{\textbf{Positions}} & \multirow{2}{*}{\textbf{Long Matches}} & \multicolumn{2}{c}{\textbf{Correct Copies after Long Matches}}\\
\cmidrule(lr){5-6}
& & & & \textbf{Share of Long Matches} & \textbf{Share of All Positions}\\
\midrule
\multirow{4}{*}{Ouro-1.4B} & GSM8K & 136,440 & 14.5\% & 52.6\% & 7.6\% \\
 & MATH-500 & 378,173 & 23.4\% & 53.7\% & 12.6\% \\
 & HumanEval+ & 31,528 & 68.4\% & 80.9\% & 55.3\% \\
 & MBPP+ & 21,198 & 4.9\% & 37.8\% & 1.9\% \\
\midrule
\multirow{4}{*}{Ouro-2.6B} & GSM8K & 136,493 & 12.8\% & 52.1\% & 6.7\% \\
 & MATH-500 & 512,529 & 25.9\% & 58.4\% & 15.1\% \\
 & HumanEval+ & 29,503 & 65.9\% & 81.2\% & 53.5\% \\
 & MBPP+ & 20,062 & 6.4\% & 42.0\% & 2.7\% \\
\midrule
\multirow{4}{*}{Inkling 2 Mini} & GSM8K & 574,917 & 19.9\% & 66.3\% & 13.2\% \\
 & MATH-500 & 504,442 & 10.9\% & 47.2\% & 5.1\% \\
 & HumanEval+ & 364,106 & 35.7\% & 69.5\% & 24.8\% \\
 & MBPP+ & 173,629 & 11.0\% & 53.0\% & 5.8\%
\\
\bottomrule
\end{tabular*}
\end{minipage}\par
\medskip

How often these matches occur varies even between two Python code generation tasks. Table~\ref{tab:copycontext} shows that on Ouro-1.4B, a match of at least seven tokens coincides with three correctly copied tokens at $55.3\%$ of all eligible positions on HumanEval+ but only $1.9\%$ on MBPP+. The same pattern holds on the other two models, with a smaller gap on Inkling~2~Mini. Match length can thus help a drafter decide when to copy, while the task shapes how often such opportunities arise.


\begin{thebibliography}{38}
\providecommand{\natexlab}[1]{#1}
\providecommand{\url}[1]{\texttt{#1}}
\expandafter\ifx\csname urlstyle\endcsname\relax
  \providecommand{\doi}[1]{doi: #1}\else
  \providecommand{\doi}{doi: \begingroup \urlstyle{rm}\Url}\fi

\bibitem[Austin et~al.(2021)Austin, Odena, Nye, Bosma, Michalewski, Dohan,
  Jiang, Cai, Terry, Le, and Sutton]{mbpp}
Austin, J., Odena, A., Nye, M., Bosma, M., Michalewski, H., Dohan, D., Jiang,
  E., Cai, C., Terry, M., Le, Q., and Sutton, C.
\newblock {Program Synthesis with Large Language Models}.
\newblock In \href{https://arxiv.org/abs/2108.07732}{\mbox{arXiv:2108.07732}},
  2021.

\bibitem[Bae et~al.(2025{\natexlab{a}})Bae, Fisch, Harutyunyan, Ji, Kim, and
  Schuster]{recursive}
Bae, S., Fisch, A., Harutyunyan, H., Ji, Z., Kim, S., and Schuster, T.
\newblock {Relaxed Recursive Transformers: Effective Parameter Sharing with
  Layer-wise LoRA}.
\newblock In \emph{International Conference on Learning Representations},
  2025{\natexlab{a}}.

\bibitem[Bae et~al.(2025{\natexlab{b}})Bae, Kim, Bayat, Kim, Ha, Schuster,
  Fisch, Harutyunyan, Ji, Courville, and Yun]{recursions}
Bae, S., Kim, Y., Bayat, R., Kim, S., Ha, J., Schuster, T., Fisch, A.,
  Harutyunyan, H., Ji, Z., Courville, A., and Yun, S.-Y.
\newblock {Mixture-of-Recursions: Learning Dynamic Recursive Depths for
  Adaptive Token-Level Computation}.
\newblock In \emph{Advances in Neural Information Processing Systems},
  2025{\natexlab{b}}.

\bibitem[Chen et~al.(2023)Chen, Borgeaud, Irving, Lespiau, Sifre, and
  Jumper]{chen}
Chen, C., Borgeaud, S., Irving, G., Lespiau, J.-B., Sifre, L., and Jumper, J.
\newblock {Accelerating Large Language Model Decoding with Speculative
  Sampling}.
\newblock In \href{https://arxiv.org/abs/2302.01318}{\mbox{arXiv:2302.01318}},
  2023.

\bibitem[Chen et~al.(2026)Chen, Liang, and Liu]{dfl}
Chen, J., Liang, Y., and Liu, Z.
\newblock {DFlash: Block Diffusion for Flash Speculative Decoding}.
\newblock In \emph{Proceedings of the International Conference on Machine
  Learning}, Proceedings of Machine Learning Research, 2026.

\bibitem[Chen et~al.(2021)Chen, Tworek, Jun, Yuan, de~Oliveira~Pinto, Kaplan,
  Edwards, Burda, Joseph, Brockman, Ray, Puri, Krueger, Petrov, Khlaaf, Sastry,
  Mishkin, Chan, Gray, Ryder, Pavlov, Power, Kaiser, Bavarian, Winter, Tillet,
  Such, Cummings, Plappert, Chantzis, Barnes, Herbert-Voss, Guss, Nichol,
  Paino, Tezak, Tang, Babuschkin, Balaji, Jain, Saunders, Hesse, Carr, Leike,
  Achiam, Misra, Morikawa, Radford, Knight, Brundage, Murati, Mayer, Welinder,
  McGrew, Amodei, McCandlish, Sutskever, and Zaremba]{human}
Chen, M., Tworek, J., Jun, H., Yuan, Q., de~Oliveira~Pinto, H.~P., Kaplan, J.,
  Edwards, H., Burda, Y., Joseph, N., Brockman, G., Ray, A., Puri, R., Krueger,
  G., Petrov, M., Khlaaf, H., Sastry, G., Mishkin, P., Chan, B., Gray, S.,
  Ryder, N., Pavlov, M., Power, A., Kaiser, L., Bavarian, M., Winter, C.,
  Tillet, P., Such, F.~P., Cummings, D., Plappert, M., Chantzis, F., Barnes,
  E., Herbert-Voss, A., Guss, W.~H., Nichol, A., Paino, A., Tezak, N., Tang,
  J., Babuschkin, I., Balaji, S., Jain, S., Saunders, W., Hesse, C., Carr,
  A.~N., Leike, J., Achiam, J., Misra, V., Morikawa, E., Radford, A., Knight,
  M., Brundage, M., Murati, M., Mayer, K., Welinder, P., McGrew, B., Amodei,
  D., McCandlish, S., Sutskever, I., and Zaremba, W.
\newblock {Evaluating Large Language Models Trained on Code}.
\newblock In \href{https://arxiv.org/abs/2107.03374}{\mbox{arXiv:2107.03374}},
  2021.

\bibitem[Cheng et~al.(2026)Cheng, Yu, Shao, Li, Xiong, Qian, Zhu, Ma, Zhang,
  Ye, Chen, Deng, Yu, Dai, Zhang, Wei, Tan, Yang, Xu, Wu, Xu, Wang, Chen, Tian,
  Bi, Hao, Chen, Cao, Zhang, Xu, Zhang, Zhao, and Liang]{ds}
Cheng, X., Yu, X., Shao, C., Li, J., Xiong, Y., Qian, Y., Zhu, J., Ma, S.,
  Zhang, X., Ye, J., Chen, Q., Deng, C., Yu, J., Dai, D., Zhang, Z., Wei, Y.,
  Tan, Y., Yang, W., Xu, R., Wu, Y., Xu, Z., Wang, X., Chen, M., Tian, R., Bi,
  X., Hao, Z., Chen, S., Cao, H., Zhang, W., Xu, A., Zhang, H., Zhao, D., and
  Liang, W.
\newblock {DSpark: Confidence-Scheduled Speculative Decoding with
  Semi-Autoregressive Generation}.
\newblock In \href{https://arxiv.org/abs/2607.05147}{\mbox{arXiv:2607.05147}},
  2026.

\bibitem[Cheong \& Yoo(2026)Cheong and Yoo]{loopvq}
Cheong, M. and Yoo, S.
\newblock {LoopVQ: Sub 1-bit KV Cache Quantization for Looped Transformers}.
\newblock In \href{https://arxiv.org/abs/2611.05304}{\mbox{arXiv:2611.05304}},
  2026.

\bibitem[Cho et~al.(2026)Cho, Cui, Kim, Han, and Han]{loops}
Cho, S., Cui, L., Kim, S., Han, D., and Han, I.
\newblock {LoopSpec: Pipelined Self-Speculative Decoding for Looped
  Transformers}.
\newblock In \href{https://arxiv.org/abs/2609.17184}{\mbox{arXiv:2609.17184}},
  2026.

\bibitem[Cobbe et~al.(2021)Cobbe, Kosaraju, Bavarian, Chen, Jun, Kaiser,
  Plappert, Tworek, Hilton, Nakano, Hesse, and Schulman]{gsm}
Cobbe, K., Kosaraju, V., Bavarian, M., Chen, M., Jun, H., Kaiser, L., Plappert,
  M., Tworek, J., Hilton, J., Nakano, R., Hesse, C., and Schulman, J.
\newblock {Training Verifiers to Solve Math Word Problems}.
\newblock In \href{https://arxiv.org/abs/2110.14168}{\mbox{arXiv:2110.14168}},
  2021.

\bibitem[Dehghani et~al.(2019)Dehghani, Gouws, Vinyals, Uszkoreit, and
  Kaiser]{universal}
Dehghani, M., Gouws, S., Vinyals, O., Uszkoreit, J., and Kaiser, {\L}.
\newblock {Universal Transformers}.
\newblock In \emph{International Conference on Learning Representations}, 2019.

\bibitem[Du \& Chung(2026)Du and Chung]{copl}
Du, W. and Chung, S.
\newblock {CopyLoop: Fast Looped Transformer Decoding via Context Copying and
  Shallow Screening}.
\newblock In \href{https://arxiv.org/abs/2610.38822}{\mbox{arXiv:2610.38822}},
  2026.

\bibitem[Fu et~al.(2026)Fu, You, Chen, Dai, Yang, and Wang]{thinkhard}
Fu, T., You, Y., Chen, Z., Dai, G., Yang, H., and Wang, Y.
\newblock {Think-at-Hard: Dynamic Looped Transformers for Improved Reasoning}.
\newblock In \emph{Proceedings of the International Conference on Machine
  Learning}, 2026.

\bibitem[Ha \& Kim(2026)Ha and Kim]{wav}
Ha, H. and Kim, J.-J.
\newblock {WaveFront Decoding: Parallelized Self-Speculative Decoding for
  Looped Language Models}.
\newblock In \href{https://arxiv.org/abs/2609.23033}{\mbox{arXiv:2609.23033}},
  2026.

\bibitem[Hendrycks et~al.(2021)Hendrycks, Burns, Kadavath, Arora, Basart, Tang,
  Song, and Steinhardt]{math}
Hendrycks, D., Burns, C., Kadavath, S., Arora, A., Basart, S., Tang, E., Song,
  D., and Steinhardt, J.
\newblock {Measuring Mathematical Problem Solving With the MATH Dataset}.
\newblock In \emph{Advances in Neural Information Processing Systems}, 2021.

\bibitem[Labonne(2024)]{opb}
Labonne, M.
\newblock {Open-PerfectBlend}.
\newblock \url{https://huggingface.co/datasets/mlabonne/open-perfectblend},
  2024.

\bibitem[Leviathan et~al.(2023)Leviathan, Kalman, and Matias]{lev}
Leviathan, Y., Kalman, M., and Matias, Y.
\newblock {Fast Inference from Transformers via Speculative Decoding}.
\newblock In \emph{Proceedings of the International Conference on Machine
  Learning}, 2023.

\bibitem[Li et~al.(2026)Li, Wang, Zhu, Wang, Yin, Shi, Chen, Dong, Chen, Pan,
  Li, Zhang, Yu, Wen, Tsang, and Zhang]{forge}
Li, S., Wang, C., Zhu, Y., Wang, Y., Yin, F., Shi, S., Chen, Y., Dong, X.,
  Chen, Q., Pan, J., Li, J., Zhang, Y., Yu, L., Wen, Y., Tsang, I., and Zhang,
  T.
\newblock {SpecForge: A Flexible and Efficient Open-Source Training Framework
  for Speculative Decoding}.
\newblock In \emph{Proceedings of the International Conference on Machine
  Learning}, 2026.

\bibitem[Li et~al.(2025)Li, Wei, Zhang, and Zhang]{e3}
Li, Y., Wei, F., Zhang, C., and Zhang, H.
\newblock {EAGLE-3: Scaling up Inference Acceleration of Large Language Models
  via Training-Time Test}.
\newblock In \emph{Advances in Neural Information Processing Systems}, 2025.

\bibitem[Lightman et~al.(2024)Lightman, Kosaraju, Burda, Edwards, Baker, Lee,
  Leike, Schulman, Sutskever, and Cobbe]{m500}
Lightman, H., Kosaraju, V., Burda, Y., Edwards, H., Baker, B., Lee, T., Leike,
  J., Schulman, J., Sutskever, I., and Cobbe, K.
\newblock {Let's Verify Step by Step}.
\newblock In \emph{International Conference on Learning Representations}, 2024.

\bibitem[Liu et~al.(2023)Liu, Xia, Wang, and Zhang]{eval}
Liu, J., Xia, C.~S., Wang, Y., and Zhang, L.
\newblock {Is Your Code Generated by ChatGPT Really Correct? Rigorous
  Evaluation of Large Language Models for Code Generation}.
\newblock In \emph{Advances in Neural Information Processing Systems}, 2023.

\bibitem[Liu et~al.(2026)Liu, Xue, Bao, Xu, Cao, Yao, and Chen]{lha}
Liu, Z., Xue, N., Bao, R., Xu, Y., Cao, X., Yao, J., and Chen, Z.
\newblock {LoopAhead: Speculating Ahead for Faster Decoding in Looped Language
  Models}.
\newblock In \href{https://arxiv.org/abs/2610.21594}{\mbox{arXiv:2610.21594}},
  2026.

\bibitem[Lu et~al.(2026)Lu, Chen, and Wang]{lma}
Lu, H., Chen, Z., and Wang, X.
\newblock {LoopMax: Aggressive Speculative Decoding for Looped Transformers}.
\newblock In \href{https://arxiv.org/abs/2612.11533}{\mbox{arXiv:2612.11533}},
  2026.

\bibitem[O'Neill \& Reid(2026)O'Neill and Reid]{lla}
O'Neill, J. and Reid, F.
\newblock {Looped Latent Attention: Cross-Loop KV Compression for Looped
  Transformers}.
\newblock In \href{https://arxiv.org/abs/2607.15456}{\mbox{arXiv:2607.15456}},
  2026.

\bibitem[Ringel \& Romano(2026)Ringel and Romano]{ddt}
Ringel, L. and Romano, Y.
\newblock {Accelerating Speculative Decoding with Block Diffusion Draft Trees}.
\newblock In \href{https://arxiv.org/abs/2604.12989}{\mbox{arXiv:2604.12989}},
  2026.

\bibitem[Saxena(2023)]{pld}
Saxena, A.
\newblock {Prompt Lookup Decoding}.
\newblock \url{https://github.com/apoorvumang/prompt-lookup-decoding}, 2023.

\bibitem[Sun et~al.(2026{\natexlab{a}})Sun, Li, Li, Lian, Lin, Zhen, Yang, Yu,
  Chen, Yuan, and Ma]{scale}
Sun, S., Li, Y., Li, X., Lian, Y., Lin, W., Zhen, H.-L., Yang, Z., Yu, X.,
  Chen, C., Yuan, M., and Ma, C.
\newblock {Scaling Up, Speeding Up: A Benchmark of Speculative Decoding for
  Efficient LLM Test-Time Scaling}.
\newblock In \emph{International Conference on Learning Representations},
  2026{\natexlab{a}}.

\bibitem[Sun et~al.(2026{\natexlab{b}})Sun, Li, Lian, Li, Zhou, Tian, Wang, Li,
  Cui, and Ma]{styleforge}
Sun, S., Li, Y., Lian, Y., Li, X., Zhou, X., Tian, A., Wang, Z., Li, H., Cui,
  Z., and Ma, C.
\newblock {Salvation Lies Within: Eliciting Inherent Style Transfer in
  Step-Distilled Diffusion Models}.
\newblock In \href{https://arxiv.org/abs/2610.05066}{\mbox{arXiv:2610.05066}},
  2026{\natexlab{b}}.

\bibitem[Sun et~al.(2026{\natexlab{c}})Sun, Li, Liu, Li, Zhen, Lin, Chen, Yu,
  Yuan, and Ma]{psd}
Sun, S., Li, Y., Liu, R., Li, X., Zhen, H.-L., Lin, W., Chen, C., Yu, X., Yuan,
  M., and Ma, C.
\newblock {PSD: Pushing the Pareto Frontier of Diffusion LLMs via Parallel
  Speculative Decoding}.
\newblock In \emph{Advances in Neural Information Processing Systems},
  2026{\natexlab{c}}.

\bibitem[Sun et~al.(2026{\natexlab{d}})Sun, Li, Liu, Lin, Zhen, Yu, Yuan, and
  Ma]{judi}
Sun, S., Li, Y., Liu, R., Lin, W., Zhen, H.-L., Yu, X., Yuan, M., and Ma, C.
\newblock {JuDi: Revisiting Judge Decoding from First Principles via
  Training-Free Distributional Divergence}.
\newblock In \emph{Proceedings of the 2026 Conference on Empirical Methods in
  Natural Language Processing}, 2026{\natexlab{d}}.

\bibitem[{Thinking Machines Lab}(2026)]{ink}
{Thinking Machines Lab}.
\newblock {Introducing Inkling 2 Mini}.
\newblock \url{https://thinkingmachines.ai/news/inkling-2-mini/}, 2026.

\bibitem[Xia et~al.(2024)Xia, Yang, Dong, Wang, Li, Ge, Liu, Li, and
  Sui]{specsv}
Xia, H., Yang, Z., Dong, Q., Wang, P., Li, Y., Ge, T., Liu, T., Li, W., and
  Sui, Z.
\newblock {Unlocking Efficiency in Large Language Model Inference: A
  Comprehensive Survey of Speculative Decoding}.
\newblock In \emph{Findings of the Association for Computational Linguistics:
  ACL 2024}, 2024.

\bibitem[Xu \& Sato(2025)Xu and Sato]{timestep}
Xu, K. and Sato, I.
\newblock {On Expressive Power of Looped Transformers: Theoretical Analysis and
  Enhancement via Timestep Encoding}.
\newblock In \emph{Proceedings of the International Conference on Machine
  Learning}, 2025.

\bibitem[Yang \& Liu(2026)Yang and Liu]{loopd}
Yang, W. and Liu, S.
\newblock {LoopD: Diffusion Drafting for Looped Language Models}.
\newblock In \href{https://arxiv.org/abs/2612.03418}{\mbox{arXiv:2612.03418}},
  2026.

\bibitem[Yao et~al.(2026)Yao, Feng, Chen, and Zhou]{loopflash}
Yao, W., Feng, Y., Chen, Y., and Zhou, W.
\newblock {LoopFlash: Multi-Token Self-Drafting and History Reuse for Looped
  Language Models}.
\newblock In \href{https://arxiv.org/abs/2612.26350}{\mbox{arXiv:2612.26350}},
  2026.

\bibitem[Zheng et~al.(2024)Zheng, Yin, Xie, Sun, Huang, Yu, Cao, Kozyrakis,
  Stoica, Gonzalez, Barrett, and Sheng]{sg}
Zheng, L., Yin, L., Xie, Z., Sun, C., Huang, J., Yu, C.~H., Cao, S., Kozyrakis,
  C., Stoica, I., Gonzalez, J.~E., Barrett, C., and Sheng, Y.
\newblock {SGLang: Efficient Execution of Structured Language Model Programs}.
\newblock In \emph{Advances in Neural Information Processing Systems}, 2024.

\bibitem[Zhu et~al.(2025)Zhu, Wang, Hua, Zhang, Li, Que, Wei, Wen, Yin, Xing,
  Li, Shi, Ma, Li, Kergan, Smith, Qu, Hui, Wu, Min, Huang, Zhou, Ye, Liu, Yang,
  Shi, Lin, Zhao, Cai, Zhang, Huang, Bengio, and Eshraghian]{ouro}
Zhu, R.-J., Wang, Z., Hua, K., Zhang, T., Li, Z., Que, H., Wei, B., Wen, Z.,
  Yin, F., Xing, H., Li, L., Shi, J., Ma, K., Li, S., Kergan, T., Smith, A.,
  Qu, X., Hui, M., Wu, B., Min, Q., Huang, H., Zhou, X., Ye, W., Liu, J., Yang,
  J., Shi, Y., Lin, C., Zhao, E., Cai, T., Zhang, G., Huang, W., Bengio, Y.,
  and Eshraghian, J.
\newblock {Scaling Latent Reasoning via Looped Language Models}.
\newblock In \href{https://arxiv.org/abs/2510.25741}{\mbox{arXiv:2510.25741}},
  2025.

\bibitem[Zhu et~al.(2026)Zhu, Huang, Zhao, and You]{fill}
Zhu, S., Huang, S., Zhao, Y., and You, J.
\newblock {LoopFill: Pipelined Multi-Token Speculative Decoding for Looped
  Transformers}.
\newblock In \href{https://arxiv.org/abs/2611.19649}{\mbox{arXiv:2611.19649}},
  2026.

\end{thebibliography}
\end{document}